\documentclass[10pt,letterpaper]{article}
\usepackage[margin=0.8in,top=0.75in,bottom=0.75in]{geometry}
\newif\ifheronPDF
\ifdefined\XeTeXpicfile
  \heronPDFtrue
\fi
\ifheronPDF
\usepackage{fontspec}
\newfontface\HeronSerifBold{fonts/LiberationSerif-Bold.ttf}[NFSSFamily=hrmB]
\newfontface\HeronSerifItalic{fonts/LiberationSerif-Italic.ttf}[NFSSFamily=hrmI]
\newfontface\HeronSerifBoldItalic{fonts/LiberationSerif-BoldItalic.ttf}[NFSSFamily=hrmBI]
\newfontface\HeronSansBold{fonts/LiberationSans-Bold.ttf}[NFSSFamily=hsfB]
\fi

\usepackage{amsmath,amssymb}
\usepackage{marvosym}
\usepackage{graphicx}
\usepackage{pdflscape}
\usepackage{booktabs}
\usepackage{caption}
\usepackage{float}
\usepackage{placeins}
\usepackage{microtype}
\ifheronPDF
\usepackage{fancybox}
\usepackage{tikz}
\fi
\usepackage[numbers,sort&compress]{natbib}
\usepackage{xcolor}
\usepackage{colortbl}
\definecolor{heronBlue}{HTML}{B3E5FF}
\definecolor{heronTeal}{HTML}{0B5756}
\definecolor{heronCharcoal}{HTML}{2C2C2C}

\definecolor{reportblue}{HTML}{007AB9}
\usepackage[colorlinks=true,linkcolor=reportblue,citecolor=reportblue,urlcolor=reportblue,bookmarksdepth=2]{hyperref}

\ifheronPDF
\makeatletter
\renewcommand\section{\@startsection{section}{1}{0pt}{1.5ex plus .3ex minus .2ex}{0.7ex}{\sffamily\bfseries\color{reportblue}\normalsize}}
\renewcommand\subsection{\@startsection{subsection}{2}{0pt}{1.2ex plus .2ex minus .2ex}{0.5ex}{\sffamily\bfseries\color{reportblue}\normalsize}}
\renewcommand\subsubsection{\@startsection{subsubsection}{3}{0pt}{1ex plus .2ex minus .2ex}{0.4ex}{\sffamily\bfseries\color{reportblue}\small}}
\makeatother
\makeatletter
\renewcommand*\l@section[2]{%
  \addpenalty\@secpenalty\addvspace{0.15em}%
  \begingroup\sffamily\bfseries\color{reportblue}%
  \@dottedtocline{1}{0em}{2.5em}{#1}{#2}%
  \endgroup}
\renewcommand*\l@subsection{\@dottedtocline{2}{2.5em}{3.2em}}
\renewcommand\@dotsep{2.5}
\makeatother

\renewenvironment{abstract}{%
  \par\setlength{\parskip}{0pt}\vspace{14pt}
  \begin{Sbox}
  \begin{minipage}{\dimexpr\linewidth+6mm-48.55pt\relax}
    \setlength{\parindent}{0pt}
    \setlength{\parskip}{0pt}
    {\centering\sffamily\bfseries\color{reportblue}%
     \fontsize{12}{13}\selectfont Abstract\par}
    \vspace{8pt}
    \normalfont\hyphenpenalty=1800\relax
    \fontsize{9.5}{12}\selectfont
}{%
  \end{minipage}\end{Sbox}%
  \noindent\makebox[\linewidth][c]{%
    \begin{tikzpicture}
      \node[draw=reportblue!80,
            rounded corners=6pt,
            line width=0.55pt,
            inner xsep=24pt,
            inner ysep=11pt,
            outer sep=0pt]{\TheSbox};
    \end{tikzpicture}}\par
}
\fi

\newcommand{\heronAffiliation}{Scalabot}
\newcommand{\heronTitleText}[1]{%
  \mbox{HERON-E0}: Scaling Unified Skill Learning#1for Humanoid Loco-Manipulation}
\ifheronPDF
\newcommand{\reporttitle}{%
  \heronTitleText{\\}}
\newcommand{\heronTeam}{%
  \includegraphics[width=0.20\linewidth]{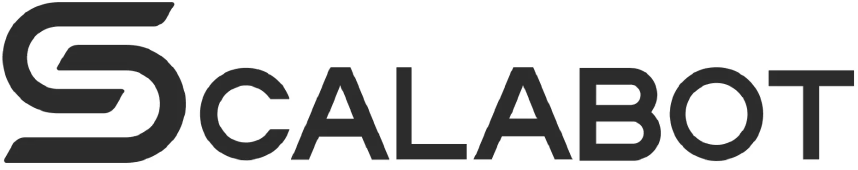}%
}

\newcommand{\reportauthors}{%
  {\sffamily\bfseries\fontsize{12}{14}\selectfont
   \hypersetup{linkcolor=black}%
   \hyperref[sec:authors]{\heronAffiliation}\par}}
\else
\title{\heronTitleText{ }}
\author{\heronAffiliation}
\date{}
\fi

\newcommand{\heronTeaserCaption}{%
  \caption[Overview of \mbox{HERON-E0}.]{%
    \textbf{Overview of \mbox{HERON-E0}.}
    A shared representation of human and robot motion supports skill transfer across tasks and embodiments.
    3D interaction grounding and subtask selection link
    task reasoning to whole-body execution.}%
  \label{fig:teaser}}

\begin{document}

\ifheronPDF
\begingroup
  \setlength{\parskip}{0pt}
  \vspace*{-10mm}

  \makeatletter
  \renewcommand{\@makefntext}[1]{%
  \noindent\@makefnmark\hspace{0.5em}#1}
  \makeatother

  {\sffamily\bfseries\fontsize{18}{21}\selectfont
   \color{reportblue}\noindent\heronTeam\par}

  \vspace{8pt}
  {\color{reportblue!85}\hrule height 0.6pt}

  \vspace{6mm}
  \centering
  {\sffamily\bfseries\fontsize{19}{21}\selectfont
   \reporttitle\par}

  \vspace{6mm}
  {\color{reportblue!85}\hrule height 0.6pt}

  \vspace{14pt}
  \reportauthors
\endgroup
\else
\maketitle
\fi
\begin{abstract}
Humanoid loco-manipulation requires whole-body skills that
can be learned across embodiments and transferred across tasks.
We rethink the design of hierarchies in embodied systems and propose
\textbf{\mbox{HERON-E0}}, a unified framework for humanoid loco-manipulation.
Central to our design is a unified, multi-skill humanoid policy that is pretrained end-to-end and connects
the outputs of \mbox{System~2} to low-level motion tracking
in \mbox{System~0}.
Within \mbox{System~2}, \textbf{\mbox{E0-Ground}} and
\textbf{\mbox{E0-Select}} provide a mid-level spatial interface
for grounding interactions in 3D and selecting subtasks
based on task progress.
We further introduce \textbf{\mbox{AFFORA-4M}}, a large-scale
dataset for action-conditioned 3D interaction grounding.
By scaling motion pretraining for \mbox{System~1} to approximately
10{,}000 hours of heterogeneous human and robot motion data,
we observe consistent reductions in future-motion prediction
error on held-out trajectories.
The same pretrained policy can be fine-tuned for manipulation,
navigation, and whole-body motion generation.
Real-world experiments demonstrate that motion pretraining
substantially improves both task success rates and data
efficiency in humanoid loco-manipulation.

\par\vspace{5pt}
{\raggedright\sffamily
 \textbf{Code:}~\url{https://github.com/Noetix-Robotics/HERON-E0}\par}

\end{abstract}

\ifheronPDF
\par\nobreak\vspace{9pt}\nobreak
\begingroup
  \edef\heronTeaserHeight{%
    \the\dimexpr\pagegoal-\pagetotal\relax}%
  \nointerlineskip
  \vbox to \heronTeaserHeight{%
    \vfil
    \setlength{\parskip}{0pt}%
    \captionsetup{type=figure,position=bottom,skip=7pt}%
    \hbox to \linewidth{\hss
    \includegraphics{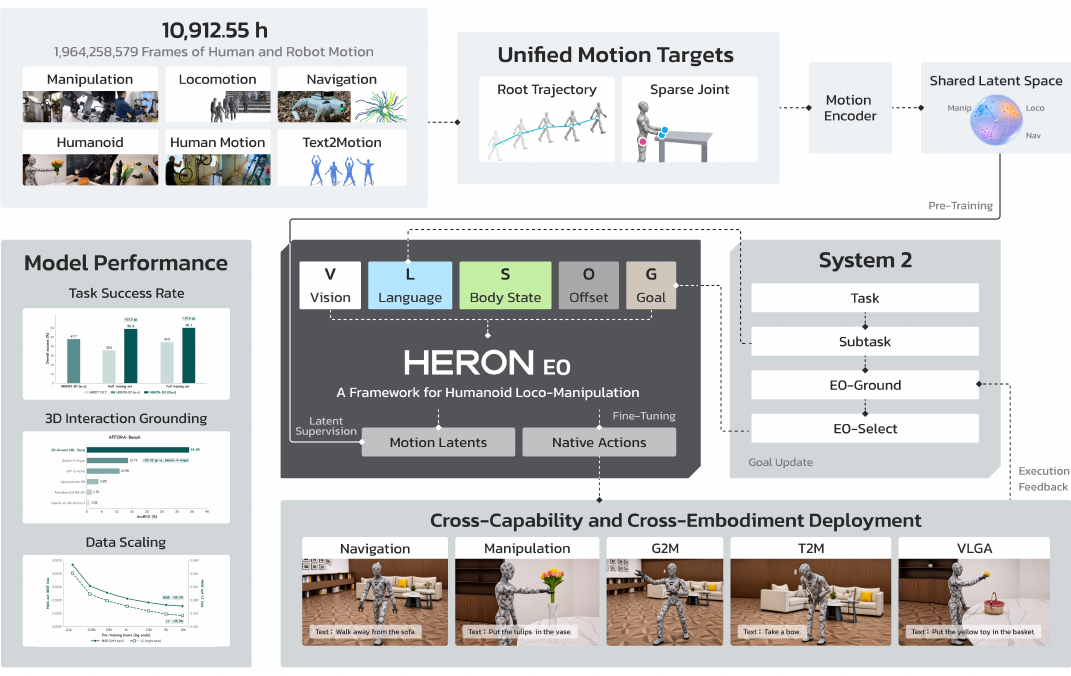}%
    \hss}%
    \heronTeaserCaption
    \vfil
  }%
\endgroup
\clearpage
\else
\begin{figure}
  \centering
  \includegraphics[width=\linewidth]{fig/paper/20261225-015755.pdf}
  \heronTeaserCaption
\end{figure}
\fi


\section{Introduction}
\label{sec:introduction}

Recent work on general-purpose humanoid robots has explored a three-level hierarchy that connects task reasoning in \mbox{System 2}, action generation in \mbox{System 1}, and low-level control in \mbox{System 0}~\citep{figure2026helix02,wei2026psi0,li2026tango,nvidia2026groot2,yang2026beyondego}.
\mbox{System 2} interprets the task instruction in the context of the observed scene and identifies the subtask to be performed~\citep{humanoid2026kinetiq,nvidia2026groot2}. \mbox{System 1} generates actions conditioned on the subtask and the robot’s sensory observations~\citep{nai2026humi,yang2026sphlm}. \mbox{System 0} translates the actions generated by \mbox{System 1} into control commands based on the robot’s current state~\citep{he2025hover,liao2026beyondmimic,luo2026sonic}.
A task instruction may specify which object to pick up while leaving the grasp location unspecified~\citep{fang2024moka,zhu2025lmaffordance3d}.
Whether the robot can reach the selected grasp point from its current stance or must first step closer depends on its kinematics and the point’s position relative to its body~\citep{zhang2025r2s2,yang2026handoff,yeom2026oclo}.
Whole-body trajectories collected through teleoperation capture how the target robot coordinates its arms, torso, and legs during such a reach. Manipulation and navigation data from other embodiments provide complementary, but often partial, observations of motion through end-effector and mobile-base trajectories. We rethink the relations among these systems and explore the paradigm of humanoid loco-manipulation from the perspective of \mbox{System 1}, seeking to answer two key questions: How can \mbox{System~1} learn a reusable whole-body motion representation
from task demonstrations that provide only partial
observations of body motion and from whole-body locomotion
trajectories used for low-level motion tracking? How should \mbox{System 2} specify the current interaction and its spatial target so that \mbox{System 1} can use this \textcolor{black}{representation} to generate motion appropriate to the robot and the scene?

To examine the first question more closely, we distinguish the motion observed during task execution from the platform-specific commands used to produce it~\citep{fu2025humanplus,he2025omnih2o}.
Trajectories collected through teleoperation on the target robot record both the robot's motion and the commands issued during execution~\citep{ze2026twist2}.
Relying solely on these trajectories would limit motion supervision for \mbox{System 1} to the behaviors observed on the target robot~\citep{jiang2025wholebodyvla,wu2026zimablue,zhang2026wholebodywam}.
Trajectories from humans and other robots offer a broader source of motion supervision, even when they contain no action labels for the target robot~\citep{kareer2024egomimic,doshi2025crossformer,wang2024hpt,zheng2026egoscale,xu2023xskill,cen2026worldbridge}.
Whole-body \textcolor{black}{locomotion} trajectories used to train low-level motion trackers capture coordination among the arms, torso, and legs~\citep{mahmood2019amass,luo2026sonic}.
Manipulation data may specify an end-effector trajectory~\citep{chi2024umi}, while navigation data may describe the position and heading of a mobile base over time~\citep{shah2023vint,wang2025vlnpe}.
On a humanoid, a specified wrist or base trajectory still leaves \mbox{System 1} to determine how the rest of the body should move.
Whole-body \textcolor{black}{locomotion} trajectories provide supervision for learning this coordination.
We therefore ask how \mbox{System 1} can learn a \textcolor{black}{whole-body motion representation} that preserves the wrist or base trajectories specified by task data while drawing on whole-body \textcolor{black}{locomotion} trajectories to learn the coordination needed for execution.

The second question arises at execution time, when \mbox{System 1} must use this motion representation to carry out the interaction specified by \mbox{System 2}. \textcolor{black}{Prior work has used subtask instructions to guide action generation in hierarchical robot policies~\citep{shi2025hirobot,black2025pi05,jiang2025galaxeag0}, while scene-graph planners reason about object states~\citep{ju2025momagraph,zhang2026chronograph} to plan interaction sequences~\citep{liu2025delta,li2026sage,yang2026epog}.}
\textcolor{black}{At the execution level, some studies predict interaction points from language~\citep{yuan2024robopoint,zhu2026spatialpoint} or identify object parts relevant to the intended action~\citep{mo2021where2act,zhu2025lmaffordance3d}, while others use 3D scene geometry to guide manipulation~\citep{huang2024rekep,huang2023voxposer} or the target's position relative to the robot to guide whole-body reaching~\citep{zhang2025r2s2,yeom2026oclo}.}
\textcolor{black}{We therefore ground a language query in the current RGB views to estimate an interaction point and direction. \mbox{System~2} uses these spatial cues and task progress to select the subtask for \mbox{System~1}.}
\textcolor{black}{For spatially guided execution, \mbox{System 1} receives the subtask instruction together with} a spatial goal derived from the 3D \textcolor{black}{interaction point predicted} in the reference camera frame.
\mbox{System 2} can update the instruction and its spatial target as new scene observations become available. Given this goal and the robot’s current state, \mbox{System 1} determines how to approach the site and which posture to adopt. On the physical humanoid, \mbox{System 0} tracks the resulting body motion.

To equip \mbox{System 1} with a reusable
\textcolor{black}{whole-body motion representation}
for these interactions, we introduce
\textbf{\mbox{HERON-E0}}, a framework for
humanoid loco-manipulation (Figure~\ref{fig:teaser}).
We pretrain \mbox{System 1} to predict future whole-body motion\textcolor{black}{. We draw on} egocentric human interaction data~\citep{hoque2026egodex} \textcolor{black}{as well as} trajectories from robot manipulation and navigation tasks.
Task trajectories \textcolor{black}{may specify wrist motion during manipulation or base motion during navigation.}
\textcolor{black}{To pretrain \mbox{System 1}, we also use whole-body locomotion trajectories of the kind used to train low-level motion trackers.}
\textcolor{black}{These trajectories} capture coordination among the arms, torso, and legs that partial task trajectories leave unobserved.
We use the motion observed in each source to construct trajectories on a canonical humanoid skeleton.
\textcolor{black}{We encode the resulting trajectories from all three sources in a shared whole-body motion representation.}
Given the observations and task cues available in each source, \textcolor{black}{\mbox{System 1} predicts} future motion in \textcolor{black}{this latent space}.
We use the pretrained \textcolor{black}{vision--language} backbone~\textcolor{black}{\citep{qwen3vl2025}} and action expert to initialize each target-robot policy.
We then fine-tune the policy on trajectories collected on the target robot.
At execution time, \mbox{System 1} generates actions conditioned on either the overall task instruction or a subtask instruction from \mbox{System 2}.
\textcolor{black}{For spatially guided execution}, \mbox{System 1} also receives a spatial goal derived from the predicted 3D interaction point.
In simulation, the fine-tuned policy predicts either native robot actions or whole-body motion latents,
depending on the benchmark's control interface.
On the physical humanoid, the policy predicts whole-body motion latents and hand commands.
\mbox{System~0} tracks the body motion encoded by these latents~\citep{luo2026sonic}.

To provide spatial guidance to the adapted policy, \textbf{\mbox{HERON-E0}} pairs the current subtask instruction with a metric 3D interaction point.
\textcolor{black}{We introduce \textbf{\mbox{E0-Ground}} to localize the interaction described by a language query in the observed scene.}
\textcolor{black}{Given the query and one or more ordered RGB views, the model predicts the 3D interaction point and the interaction direction.}
The predicted coordinates are expressed in meters in the first view's camera frame, even when the site is visible only in an auxiliary view.
We train \textbf{\mbox{E0-Ground}} on \textbf{\mbox{AFFORA-4M}}, a dataset of approximately four million single-view and multi-view examples.
To construct the training targets, we annotate each interaction site in a view where it is visible, recover its 3D position using scene geometry, and express that position in the reference camera frame.
For policies fine-tuned with spatial goals, the execution interface transforms the predicted point into the robot base frame and converts it to the goal representation used during fine-tuning.
\textcolor{black}{Depending on the policy, this goal guides navigation, end-effector motion, or the whole-body motion used to approach the interaction site.}
\textcolor{black}{In a multi-step task, the outcome of an earlier interaction can change which subtask the robot should attempt next. We introduce \textbf{\mbox{E0-Select}} to make this choice.}
\textcolor{black}{\textbf{\mbox{E0-Select}} uses the point and direction predicted by \textbf{\mbox{E0-Ground}}, together with the task goal, current scene observation, and execution history, to select a subtask whose prerequisites are met.}
\textcolor{black}{The resulting instruction specifies what \mbox{System~1} should do and which object or part it should interact with.}
After each \textcolor{black}{subtask attempt}, the task layer uses the latest scene observation to decide whether to continue the current action, update its spatial target, or proceed to the next interaction.

We evaluate \textbf{\mbox{HERON-E0}} on RoboCasa-GR1~\citep{nasiriany2024robocasa,bjorck2025grootn1}, HUMANO~\citep{fu2026humano}, and physical humanoid tasks.
\mbox{System~1} predicts native robot actions on RoboCasa-GR1 and whole-body motion latents on HUMANO and on the physical humanoid.
After fine-tuning on the same real-robot demonstrations,
\textbf{\mbox{HERON-E0}} achieves a mean success rate of \textbf{90.0\%}
across five tasks, compared with \textbf{72.0\%} for the baseline
without motion pretraining (Table~\ref{tab:real-vla}).
\textcolor{black}{We further evaluate the role of spatial goals
in real-world manipulation. Across three tasks, providing
\mbox{System~1} with a spatial goal derived from the 3D interaction
point predicted by \textbf{\mbox{E0-Ground}} increases the mean
success rate from \textbf{86.7\%} to \textbf{100.0\%}
(Table~\ref{tab:vla-vlga}).
We also evaluate the two components of the mid-level spatial
interface separately, assessing \textbf{\mbox{E0-Ground}} on
\textbf{\mbox{AFFORA-Bench}} and \textbf{\mbox{E0-Select}} on
MomaGraph-Bench~\citep{ju2025momagraph}.}

Our contributions are fourfold.

\begin{enumerate}
  \item We pretrain a single loco-manipulation policy in
\textbf{\mbox{HERON-E0}} on task demonstrations and whole-body
locomotion trajectories \textcolor{black}{through future-motion
prediction} in a shared whole-body motion representation. The pretrained policy provides a common initialization for native-action prediction and latent whole-body control.
  
  \item The same pretrained \mbox{System~1} policy in \textbf{\mbox{HERON-E0}} can be fine-tuned for manipulation, navigation, whole-body motion generation, and real-world loco-manipulation. Increasing the amount of pretraining data reduces future-motion prediction error on held-out trajectories, while motion pretraining improves data efficiency in real-world loco-manipulation.

  \item We develop a mid-level spatial interface for whole-body skills. \textcolor{black}{\textbf{\mbox{E0-Ground}} predicts a metric 3D interaction point and an interaction direction from language and RGB views. \textbf{\mbox{E0-Select}} uses these spatial cues and task progress to select the next subtask for \mbox{System~1}.}

  \item We construct \textbf{\mbox{AFFORA-4M}}, a dataset of 4{,}007{,}305 single-view and multi-view examples for action-conditioned 3D interaction grounding. Our pipeline uses scene geometry to map annotations from a view where the interaction site is visible into the reference camera frame.
\end{enumerate}

\section{Grounded Interaction Goals}
\label{sec:spatial-progress-method}
\label{sec:spatial-method}

\textcolor{black}{In \textbf{\mbox{HERON-E0}}, a mid-level spatial
interface connects task reasoning in \mbox{System~2} with action
generation in \mbox{System~1}. For spatially guided loco-manipulation,
\mbox{System~2} specifies which interaction the robot should perform
and where it should take place. \mbox{System~1} determines how to
coordinate whole-body motion to carry out the interaction.}

A \textcolor{black}{subtask instruction} can identify
\textcolor{black}{the target object or part} and describe the intended
interaction while leaving \textcolor{black}{the precise interaction site}
unspecified.
To localize the interaction site, we introduce \textbf{\mbox{E0-Ground}}.
\textcolor{black}{We call its natural-language input the grounding query.
A subtask instruction can serve directly as this query when it specifies
the intended interaction and its target.}
\textcolor{black}{Given this query and one or more ordered RGB views,
\textbf{\mbox{E0-Ground}} predicts a 3D interaction point and an interaction
direction. The point's coordinates are expressed in meters in the camera
frame of the first view}
(Section~\ref{sec:spatial-task}).
For spatially guided loco-manipulation, \mbox{System~1} receives the
\textcolor{black}{subtask instruction} together with a spatial goal derived from
\textcolor{black}{the 3D interaction point predicted by \textbf{\mbox{E0-Ground}}}
(Section~\ref{sec:grounded-interface}).
To train \textbf{\mbox{E0-Ground}}, we construct
\textcolor{black}{\textbf{\mbox{AFFORA-4M}}, a dataset} of approximately
four million single-view and multi-view examples annotated with
3D interaction points.
To evaluate 3D interaction grounding in real-world scenes,
we construct \textcolor{black}{\textbf{\mbox{AFFORA-Bench}}, a benchmark}
using human annotations of interaction sites in LiDAR scans
(Section~\ref{sec:spatial-data}).

In a multi-step task, the overall instruction may specify several
interactions. \textcolor{black}{We introduce \textbf{\mbox{E0-Select}} to
choose the next subtask based on task progress and spatial cues from
the current scene} (Section~\ref{sec:interaction-selection}).
\textcolor{black}{\textbf{\mbox{E0-Ground}} first predicts the 3D interaction
point and the interaction direction. \textbf{\mbox{E0-Select}} uses these
predictions together with the task goal, current scene observations,
and execution history to select the next subtask.} The resulting \textcolor{black}{subtask instruction specifies
the intended action and its target object or part for \mbox{System~1}}.

\subsection{Action-Conditioned 3D Grounding}
\label{sec:spatial-task}

We define action-conditioned 3D grounding as predicting where
\textcolor{black}{the manipulation operation specified in the grounding query}
should be performed in the observed scene.
Different \textcolor{black}{operations} on the same object may involve
different parts~\citep{mo2021where2act}. \textcolor{black}{For placement}, a suitable site may lie on a supporting surface or inside
a receptacle. At task step \(t\), \textcolor{black}{let \(q_t\) denote the grounding query.}
Given \(q_t\) and an ordered \textcolor{black}{tuple} of \(K\) RGB views
\(I_t=(I_{t,1},\ldots,I_{t,K})\), \textbf{\mbox{E0-Ground}} predicts a
single 3D interaction point. \textcolor{black}{Let \(r\) denote the camera
frame of the first input view \(I_{t,1}\). We write \(f_\theta\) for the
function that maps the query and RGB views to the coordinates of the
interaction point in \(r\), where \(\theta\) denotes the model parameters.
The predicted coordinates are}
\begin{equation}
  \hat{\mathbf p}_t^{\,r}
  = f_\theta(q_t,I_t)
  \textcolor{black}{= (\hat{x}_t^{\,r},\hat{y}_t^{\,r},\hat{z}_t^{\,r})^\top}
  \in\mathbb R^3,
  \label{eq:interaction-point-prediction}
\end{equation}
\textcolor{black}{where the origin of the reference frame \(r\) is the optical
center of the camera corresponding to the first input view.
Coordinates are expressed in meters. The positive \(x\)-axis points
right, the positive \(y\)-axis points down, and the positive \(z\)-axis
points forward along the optical axis.} This convention
applies to a single image and to multi-view inputs with two to seven
images. An auxiliary view can reveal a site that is occluded in the
reference image or outside its field of view. The model still predicts
the site's coordinates in frame \(r\).

\textcolor{black}{At inference, \textbf{\mbox{E0-Ground}} predicts the 3D
interaction point directly from the grounding query and the ordered RGB
views, without requiring camera intrinsics or extrinsics as inputs.}
\textcolor{black}{For spatially guided execution, let \(\mathbf g_t\)
denote the spatial goal supplied to \mbox{System~1} at task step \(t\).
The interface in Section~\ref{sec:grounded-interface} first transforms
the predicted point from the reference camera frame \(r\) to the robot
base frame \(b\) using the calibrated rotation \(\mathbf R_{b\leftarrow r}\)
and translation \(\mathbf t_{b\leftarrow r}\). It then maps the point
to \(\mathbf g_t\) using the goal mapping \(\Phi_e\) from policy
fine-tuning.} We write these two steps as
\begin{equation}
  \hat{\mathbf p}_t^{\,b}
    = \mathbf R_{b\leftarrow r}\hat{\mathbf p}_t^{\,r}
      +\mathbf t_{b\leftarrow r},
  \qquad
  \mathbf g_t = \Phi_e(\hat{\mathbf p}_t^{\,b},s_t),
  \label{eq:hh-spatial-goal}
\end{equation}
\textcolor{black}{\textcolor{black}{where} \(e\) indexes the target robot's action representation
and \(s_t\) denotes the current robot state, which the mapping uses when required.}
\mbox{System~1} generates actions conditioned on \(\mathbf g_t\),
the subtask instruction, the current visual observations, and the robot
state.

\subsection{\mbox{AFFORA-4M} and \mbox{AFFORA-Bench}}
\label{sec:spatial-data}
\label{sec:affora-corpus}

\textcolor{black}{To train \textbf{\mbox{E0-Ground}} to predict 3D interaction
points from language and RGB observations, we construct a dataset of
4{,}007{,}305 single-view and multi-view training examples.
Each example pairs a grounding query and one to seven ordered RGB views
with an annotated 3D interaction point, expressed in meters in the
camera frame of the first view.
We call this dataset \textbf{\mbox{AFFORA-4M}}.}
For example, an instruction
to lower a vehicle window is paired with a point on the corresponding
window switch.

Indoor scene sources for \mbox{AFFORA-4M} include
ARKitScenes~\citep{baruch2021arkitscenes},
ScanNet~\citep{dai2017scannet},
ScanNet++~\citep{yeshwanth2023scannetpp},
3RScan~\citep{wald2019rio},
Matterport3D~\citep{chang2017matterport3d},
MultiScan~\citep{mao2022multiscan},
Hypersim~\citep{roberts2021hypersim}, and
HM3D~\citep{ramakrishnan2021hm3d}.
Video sources include Ego4D~\citep{grauman2022ego4d},
Ego-Exo4D~\citep{grauman2024egoexo4d},
EgoVerse~\citep{punamiya2026egoverse},
and DL3DV-10K~\citep{ling2024dl3dv}.

The dataset comprises 1{,}293{,}945 general and egocentric single-view
examples, 1{,}006{,}729 indoor single-view examples, and 1{,}706{,}631
multi-view examples. It covers interactions such as grasping and
releasing, opening and closing, pressing and pushing, and placing and
inserting objects. Single-view and multi-view examples pose the same
prediction task. In a multi-view example, however, the interaction site may be visible only in an
auxiliary view. Constructing such an example requires a way to annotate
the site in that view and recover its position in the reference frame.

\begin{figure}[!htb]
  \centering
  \captionsetup{skip=4pt}
  \ifheronPDF
    \includegraphics{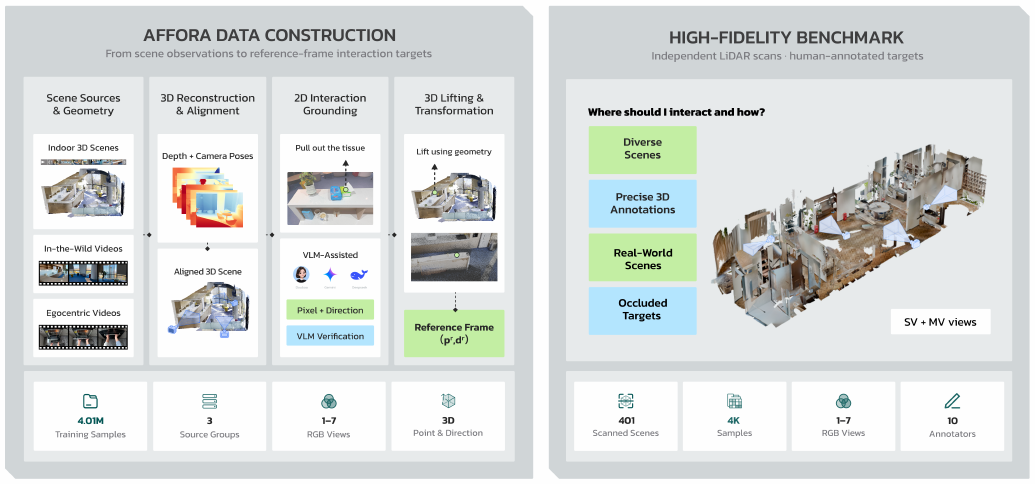}%
  \else
    \includegraphics[width=\linewidth]{fig/paper/WBS-5.pdf}%
  \fi
  \caption{\textbf{Construction of \mbox{AFFORA-4M} and \mbox{AFFORA-Bench}.}
  \textbf{Left.} For \mbox{AFFORA-4M}, we annotate each interaction site
  in a view where it is visible and use scene geometry to express
  its 3D coordinates in meters in the reference camera frame.
  \textbf{Right.} \mbox{AFFORA-Bench} contains 4{,}000 human-annotated
  examples from 401 real-world scenes. We collected the LiDAR scans
  for this benchmark separately from the training data.}
  \label{fig:affora-pipeline}
\end{figure}

\paragraph{Geometry-guided target construction.}
\textcolor{black}{For each interaction site, we select a single view
in which it is visible, even when several input views show the site.
We use model-assisted review to verify that the selected site is
appropriate for the interaction described in the grounding query.
We express the final 3D annotation in meters in the reference camera
frame} (Figure~\ref{fig:affora-pipeline}).

\textcolor{black}{Let \(j\) index the annotation view. When constructing
a training target from an image point and its depth, we denote the
homogeneous pixel coordinates by
\(\tilde{\mathbf u}_j=(u_j,v_j,1)^\top\), the optical-axis depth by
\(z_j\), and the camera intrinsic matrix by \(\mathbf K_j\).
We back-project the image point into 3D and use the camera poses to
transform it first into the scene frame \(w\) and then into the reference
camera frame \(r\)}~\citep{hartley2004multipleview}.
The resulting coordinates are
\begin{equation}
  \begin{alignedat}{2}
    &\mathbf p^{\,w}
      &&= \mathbf R_{w\leftarrow j}
         \bigl(z_j\mathbf K_j^{-1}\tilde{\mathbf u}_j\bigr)
         + \mathbf t_{w\leftarrow j},\\
    &\mathbf p^{\,r}
      &&= \mathbf R_{r\leftarrow w}\mathbf p^{\,w}
         + \mathbf t_{r\leftarrow w},
  \end{alignedat}
  \label{eq:reference-frame-transformation}
\end{equation}
where the rotation \(\mathbf R_{a\leftarrow b}\) and translation
\(\mathbf t_{a\leftarrow b}\) map a point from frame \(b\) to frame
\(a\). If a source provides a pixel-aligned 3D point map in the scene
frame, we read \(\mathbf p^{\,w}\) at the \textcolor{black}{corresponding pixel} and apply the
second transformation directly. For scanned and rendered scenes, we use
the source-provided metric geometry. For videos with incomplete
geometry, we estimate the missing geometry with Depth Anything~3~\citep{lin2026depthanything3}
and apply the scale conversion used for that source. \textcolor{black}{In a single-view example, the annotation
view and the reference view coincide.} In a multi-view example, the annotation may come from
another camera. Once the scene point is known, the reference camera pose
determines \(\mathbf p^{\,r}\) even if the site has no visible pixel in
the reference image.

\begin{figure}[!htb]
  \centering
  \captionsetup{skip=4pt}
  \ifheronPDF
    \includegraphics{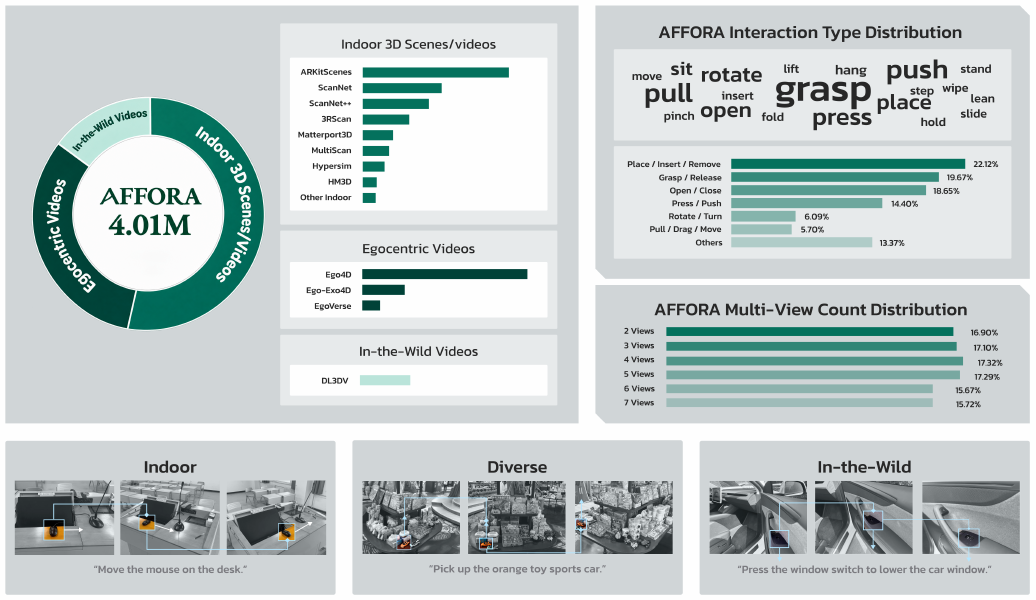}%
  \else
    \includegraphics[width=\linewidth]{fig/paper/WBS-6.pdf}%
  \fi
  \caption{\textbf{\mbox{AFFORA-4M} annotations and dataset composition.}
  The examples show the sites marked for different action instructions.
  The charts summarize interaction types across the dataset and input
  view counts among multi-view examples.}
  \label{fig:affora-data}
\end{figure}

\paragraph{Dataset filtering and model training.}
We use automated checks and model-assisted review to exclude candidates
with image artifacts, mismatches between the query and the marked site,
or unreliable 3D coordinates. Ten experts reviewed 100{,}000 candidates
to inform the filtering criteria. Applying these criteria to more than
five million candidates yielded the training set described above.
Figure~\ref{fig:affora-data} shows representative annotations and the
distributions of interaction types and view counts.

We initialize \textbf{\mbox{E0-Ground (4B)}} from
Qwen3-VL-4B-Instruct~\citep{qwen3vl2025} and fine-tune it on
\textbf{\mbox{AFFORA-4M}} for one epoch.
During supervised fine-tuning, we update all parameters of the
vision encoder, vision--language merger, and language model
using an autoregressive objective. \textcolor{black}{The target response includes the 3D point
in the reference camera frame and an interaction-mode label specifying
the type of interaction and its intended direction of motion.} Single-view and multi-view examples
share this response format, so either subset or their union can
supervise the same prediction. The 3D point is the quantity used for
spatial goal conditioning and for localization evaluation.

\paragraph[Real-world evaluation.]{\textcolor{black}{Real-world evaluation.}}
\textcolor{black}{\textbf{\mbox{AFFORA-Bench}} contains 4{,}000 human-annotated
examples from 401 real-world scenes. We collected the LiDAR scans for
this benchmark separately from the training data.} \textcolor{black}{\textbf{\mbox{AFFORA-Bench}}} comprises
1{,}000 single-view
examples and 3{,}000 multi-view examples, with 500 examples at each view
count from two to seven. Annotators select an interaction site directly
on the scanned 3D mesh or mark a pixel in an image and back-project it
using measured depth. We use the camera poses recorded during
acquisition to express each annotated point in the first view's camera
frame. The benchmark includes sites visible in the reference image and
sites visible only in an auxiliary view. As a consistency check, we
aligned the LiDAR scans with independently acquired RGB-D scans and
found a median distance of 2~cm between corresponding points.

\textcolor{black}{For localization evaluation, a prediction is valid if
its three coordinates can be parsed as finite numbers. Let \(N\)
denote the total number of evaluated examples and \(\mathcal V\) the
set of indices with valid predictions.} For an example \(i\)
with a valid prediction, we measure the Euclidean
distance \(e_i\) between the predicted point \(\hat{\mathbf p}_i^{\,r}\)
and its annotation \(\mathbf p_i^{\,r}\). For a distance threshold
\(\tau\), the localization accuracy is the percentage of all evaluated
examples whose predictions fall within \(\tau\) of their annotations.
\textcolor{black}{Using \(\mathbf 1[\cdot]\) to denote the indicator function, we define}
\begin{equation}
  e_i=\bigl\|\hat{\mathbf p}_i^{\,r}-\mathbf p_i^{\,r}\bigr\|_2,
  \qquad
  \operatorname{Acc}@\tau =
  \frac{100}{N}\sum_{i\in\mathcal V}\mathbf 1[e_i\leq\tau],
  \qquad \tau\in\{0.05,\,0.10,\,0.50\}\,\mathrm{m},
  \label{eq:localization-accuracy}
\end{equation}
with invalid predictions counted
as failures at every threshold. We compute distance statistics over
valid predictions. Section~\ref{sec:spatial-evaluation} reports localization results \textcolor{black}{when the grounding query
already specifies the intended interaction and the object or part
involved}.

\subsection{Progress-Conditioned Interaction Selection}
\label{sec:interaction-selection}

\textcolor{black}{In multi-step execution, \textbf{\mbox{E0-Ground}} first
localizes the interaction site as described in
Section~\ref{sec:spatial-task} and supplies the 3D interaction point
and interaction direction to \textbf{\mbox{E0-Select}}. Which subtask the
robot should attempt next also depends on the outcome of its previous
attempt and any ordering constraints in the overall instruction.
\textbf{\mbox{E0-Select}} uses the spatial predictions, task goal, current
scene observations, and execution history to select a subtask whose
prerequisites are met. The task layer passes the corresponding subtask
instruction to \mbox{System~1}.}

To train \textcolor{black}{the selector}, we annotate the conditions under
which each interaction becomes valid and use these annotations to
construct \textcolor{black}{pairs of candidate interactions, one valid
and one invalid at the current step}. We train the selector on
sequences of such decisions. During execution, a new observation after
each subtask attempt allows the task layer to update the goal.

\begin{figure}[!htb]
  \centering
  \captionsetup{skip=4pt}
  \ifheronPDF
    \includegraphics{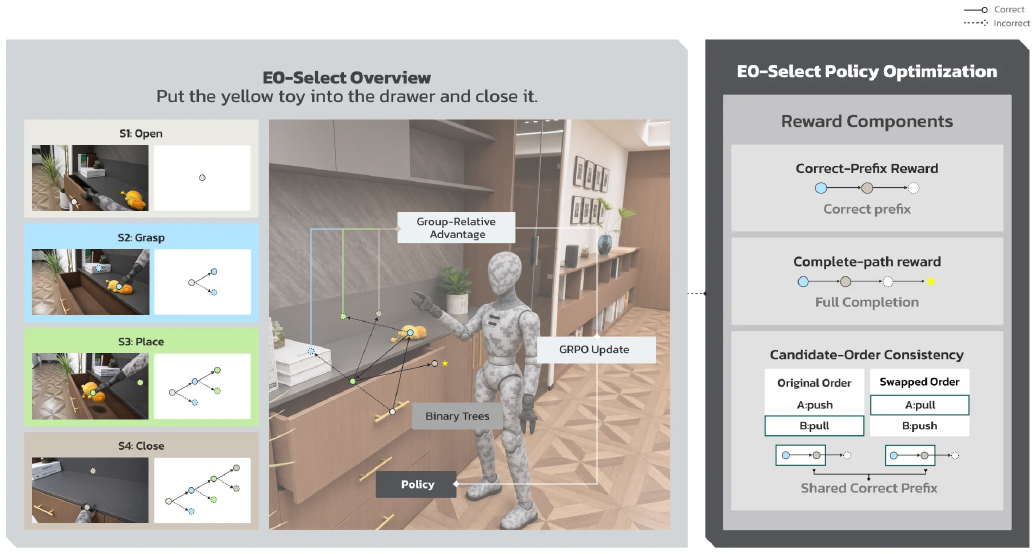}%
  \else
    \includegraphics[width=\linewidth]{fig/paper/Figure7_S3.pdf}%
  \fi
  \caption{\textbf{Training \mbox{E0-Select} on sequences of binary decisions.}
  \textbf{Left.} Physical preconditions and instruction order determine
  which interaction is admissible in each candidate pair. A correct
  choice advances the offline rollout to the next annotated stage.
  \textbf{Right.} The base reward combines credit for the correct
  prefix with a completion bonus. A shared term rewards the prefix
  completed correctly under both candidate orderings.}
  \label{fig:selection-grpo}
\end{figure}

\paragraph{Physical preconditions and instruction order.}
We decompose each task into subgoals and annotate the actions and target
objects or parts that each subgoal requires. \textcolor{black}{Two types of constraints} determine
which interactions are admissible at a given step. A physical
precondition specifies a required scene state. For example, a compartment
must be open before an object can be placed inside it. An ordering
constraint comes from the instruction and can apply even when both
targets are already accessible. \textcolor{black}{ Figure~\ref{fig:selection-grpo} \textcolor{black}{illustrates} how
an admissible interaction is paired with an invalid alternative at
the same stage to form a training decision.}

\paragraph{Supervised initialization and offline rollouts.}
\textcolor{black}{We construct a separate set of supervised fine-tuning
examples for \textbf{\mbox{E0-Select}} using data sources from
\textbf{\mbox{AFFORA-4M}} (Section~\ref{sec:spatial-data}). The examples cover
single-view and multi-view interaction grounding, spatial question
answering, and task-oriented interactions. We use these examples to
initialize the selector by supervised fine-tuning.}

\textcolor{black}{We compute the supervised loss on response tokens only.
The geometric annotations available for supervision vary across sources
and may include a 2D image point, a metric 3D point in a specified
reference frame, or an interaction direction. For each example, only
the annotated geometric fields contribute to the loss. For example,
if a source provides a 2D image point but no metric 3D position, the
image coordinates provide supervision for that point and the missing
3D coordinates are excluded from the loss.}

For sequential training, each decision pairs a valid next interaction
with an alternative that \textcolor{black}{specifies the wrong object or
part for the intended interaction}, violates a physical precondition,
or conflicts with the order specified by the instruction. We revise
or exclude ambiguous pairs.

During an offline rollout, the scene images remain fixed. At each
decision, the selector receives the goal, scene images, annotated
progress, its own response history, and the two candidates. A correct
choice advances the rollout to the next annotated stage, and the
generated response becomes part of the history. An incorrect choice or
a response that cannot be parsed as a selection ends the rollout.

\paragraph{Multi-turn policy optimization.}
We use Group Relative Policy Optimization
(GRPO)~\citep{shao2024deepseekmath} to optimize sequences of decisions.
Let \(T>0\) denote the number of scored decisions, fixed before
generation. A final step containing only one candidate is excluded
from \(T\). Let \(K\) be the number of consecutive correct choices
before termination, with \(K=T\) for full completion. \textcolor{black}{The base reward combines the fraction of
consecutive correct decisions with a bonus for completing
the entire sequence}
\begin{equation}
  R(K,T)=\alpha\frac{K}{T}+(1-\alpha)\mathbf 1[K=T],
  \label{eq:selection-base-reward}
\end{equation}
\textcolor{black}{where \(\alpha\) denotes the weight on the fraction of
scored decisions completed correctly before termination.}
To account for sensitivity to candidate order, we generate two rollouts
\(i\) and \(j\) for the same task and reverse the order of the two
candidates at each corresponding decision. With correct prefix lengths
\(K_i\) and \(K_j\), \textcolor{black}{let \(\lambda\) denote the weight
on the reward shared by the two rollouts. The reward for rollout \(i\)
is}
\begin{equation}
  \widehat R_i=(1-\lambda)R(K_i,T)
            +\lambda R\!\left(\min\{K_i,K_j\},T\right),
  \label{eq:selection-order-reward}
\end{equation}
where the shared term rewards the initial sequence of choices made correctly
under both orderings. It includes the completion bonus only when both
rollouts complete all \(T\) decisions \textcolor{black}{correctly}. We normalize rewards within each
group to compute advantages and apply a clipped policy objective with
\textcolor{black}{Kullback--Leibler (KL) regularization} to the generated
response tokens. \textcolor{black}{The consecutive correct choices along a rollout in
Figure~\ref{fig:selection-grpo} form the prefix of length \(K\)
scored by \(R(K,T)\).} Section~\ref{sec:progress-evaluation}
evaluates selection separately on an independent set of four-option
questions.

\paragraph{Closed-loop goal updates.}
After each subtask attempt, the task layer obtains a new scene
observation. \textcolor{black}{If the intended state change has yet to
occur, the task layer can retain the current subtask and use
\textbf{\mbox{E0-Ground}} to update its spatial goal. When a new subtask
decision is needed, \textbf{\mbox{E0-Ground}} first updates the interaction
point and direction from the current views and the grounding query.
\textbf{\mbox{E0-Select}} then uses these spatial cues, the task goal, the
observation, and the execution history to select the next subtask.
The task layer passes the resulting instruction to \mbox{System~1}.}

\section{Training Pipeline}
\label{sec:method}

\subsection{Overview}
\label{sec:training-overview}

\mbox{System~1} learns to predict future whole-body motion from recordings that
differ in how much of the body they observe. Manipulation demonstrations
may provide end-effector trajectories, sometimes together with the motion
of a mobile base. Navigation recordings may provide only a planar path
and heading. Whole-body locomotion trajectories of the kind used to train
low-level motion trackers capture how the arms, torso, and legs move together.

\begin{figure}[!htb]
  \centering
  \captionsetup{skip=4pt}
  \ifheronPDF
    \includegraphics{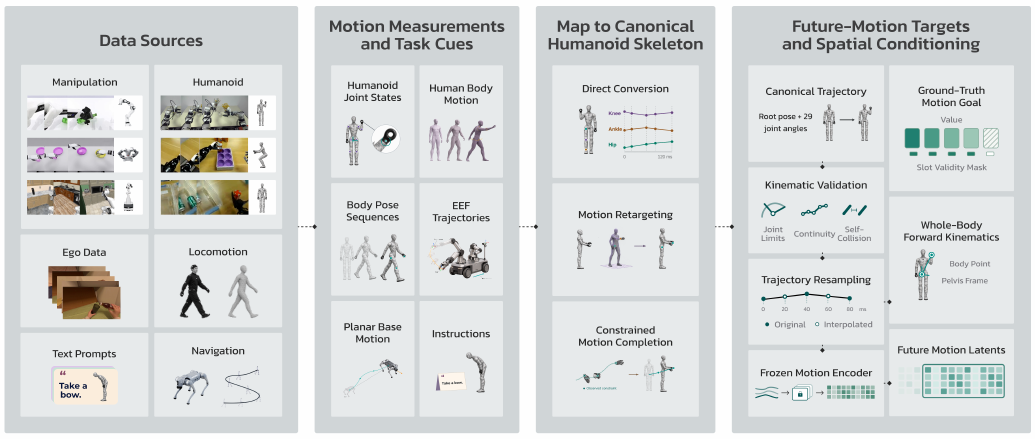}%
  \else
    \includegraphics[width=\linewidth]{fig/paper/WBS-4.pdf}%
  \fi
  \caption{\textbf{Future-motion targets and spatial conditioning.}
  We map recorded motion to a canonical humanoid skeleton.
  For partially observed motion, the available root or wrist
  trajectories constrain motion completion. After kinematic validation and resampling,
\textcolor{black}{a fixed mapping converts each trajectory
into} a sequence of motion latents. \mbox{System~1} predicts
  future segments of this sequence. Motion points computed by
  forward kinematics in the pelvis frame serve as optional
  conditioning inputs.}
  \label{fig:data-pipeline}
\end{figure}

\textcolor{black}{Preprocessing identifies the body measurements available
in each recording and aligns their timestamps and coordinate conventions
(Section~\ref{sec:source-preprocessing}). Whole-body recordings on the
canonical skeleton require only joint reordering and resampling, while
those on other skeletons require retargeting. When only part of the body
is observed, the mapped measurements constrain the completion of the
trajectory (Section~\ref{sec:canonical-skeleton}).
When geometric targets are available, we refine the completed
trajectory to track them.
\textcolor{black}{Each converted trajectory subsequently undergoes
kinematic validation.}
Each accepted trajectory is mapped to a shared whole-body motion
representation \textcolor{black}{(Figure~
\ref{fig:data-pipeline})}.
Within each training window, \mbox{System~1} predicts a future segment of
this representation from the available observations and task cues
(Section~\ref{sec:hh-stage-i}).}

\subsection{Data Preprocessing}
\label{sec:data}
\label{sec:source-preprocessing}

\paragraph{Data sources.}
We draw on over 10{,}000 hours of recorded human and robot motion from
public datasets and in-house real and simulated recordings
(Table~\ref{tab:hh-motion-sources}). Text prompts provide an additional
source for offline motion generation. 

\begin{table}[htbp]
  \centering\small
  \captionsetup{position=top,skip=6pt}
  \renewcommand{\arraystretch}{1.12}
  \caption{\textbf{Motion data for policy pretraining.}
  The first five rows list sources of human and robot motion.
  We use text prompts to generate whole-body motion offline and
  exclude the generated trajectories from the reported recording duration.}
  \label{tab:hh-motion-sources}
  \begin{tabular}{@{}p{0.34\linewidth}@{\hspace{0.04\linewidth}}p{0.62\linewidth}@{}}
    \toprule
    \textbf{Category} & \textbf{Data sources} \\
    \midrule
    Egocentric human motion
      & \raggedright EgoDex~\citep{hoque2026egodex},
        Xperience-10M~\citep{ropedia2026xperience},
        EgoSuite~\citep{lightwheel2025egosuite} \tabularnewline
    \addlinespace[0.25em]
    Humanoid loco-manipulation
      & \raggedright HIW-500~\citep{bitrobot2026hiw500},
        UnifoLM-G1~\citep{unitreeUnifolmG1},
        Humanoid~Everyday~\citep{zhao2026humanoideveryday},
        GR00T-X-Embodiment-Sim~\citep{nvidia2025grootxsim},
        in-house recordings \tabularnewline
    \addlinespace[0.25em]
    Robot manipulation
      & \raggedright AgiBot~World~\citep{bu2025agibotworld,agibotworld2026},
        KUAVO-VLA-1.0~\citep{lejoin2026kuavovla},
        Zerith-H1-1K~\citep{han2026zerith},
        RoboCasa~Arm~\citep{nasiriany2024robocasa},
        RoboTwin~\citep{mu2025robotwin},
        TienKung-Sim~\citep{hou2025robomind20} \tabularnewline
    \addlinespace[0.25em]
    Navigation
      & \raggedright R2R-PE~\citep{anderson2018r2r,wang2025vlnpe},
        in-house GO2 recordings \tabularnewline
    \addlinespace[0.25em]
    Whole-body reference trajectories
      & \raggedright CLAW~\citep{cao2026claw},
        TEXEDO/AMASS~\citep{cao2026texedo,mahmood2019amass},
        ChingMu~MotionDecode~\citep{chingmu2026motiondecode},
        OMG-Data~\citep{huang2026omg} \tabularnewline
    \addlinespace[0.25em]
    Text prompts
      & \raggedright Task descriptions, behavior instructions, action labels,
        and text annotations \tabularnewline
    \bottomrule
  \end{tabular}
\end{table}

\paragraph{Measurement standardization.}
Within each recording, \textcolor{black}{the source motion streams are aligned in time and expressed using} \textcolor{black}{standardized} units, axis conventions, and quaternion component
ordering. \textcolor{black}{Each pose retains its reference frame and the calibration or skeleton definition} needed to interpret it, as applicable. \textcolor{black}{When RGB
observations or language annotations are available, the source reader
preserves the image timestamps and associated text.}

\textcolor{black}{For manipulation, the end-effector pose is either
recorded directly or obtained from the joint states by forward
kinematics (FK). Its physical meaning depends on whether the tracked
frame is attached to the wrist, flange, or tool center point (TCP).
A calibrated tool offset relates these frames when available. In mobile manipulation recordings, synchronization with the
base trajectory allows the \textcolor{black}{end-effector motion}
to be expressed relative to the moving base. Navigation trajectories describe planar displacement and heading
relative to the route origin.}

\paragraph{Source trajectory filtering.}
\textcolor{black}{An episode is eligible for conversion when its required
motion streams can be read and synchronized and the calibration or joint
mapping needed for that conversion is available. Missing optional RGB
observations and language annotations are marked as unavailable.}

\textcolor{black}{Filtering criteria depend on the quantity measured by
the source. A required \textcolor{black}{wrist trajectory} is rejected if
tracking is lost or its position changes
abruptly. When a conversion requires
\textcolor{black}{both wrists}, both trajectories must meet these
criteria. If independent endpoint measurements accompany
joint states, the recorded and FK-derived positions are compared at
matched timestamps, at the same physical point, and in the same
coordinate frame. The comparison extends to orientation when both
sources provide it. Navigation recordings are screened for discontinuities
in planar base position and heading. Records supplied with compatible
precomputed motion latents enter at training-window construction.}

\subsection{Canonical Humanoid Skeleton}
\label{sec:canonical-skeleton}
\label{sec:data-processing}

\textcolor{black}{We define the canonical skeleton using the
kinematic model of a humanoid robot~\citep{unitree_robot_description}.}
\textcolor{black}{The canonical root frame is the pelvis frame.} At frame $t$, its
floating-base configuration is
$x_t=(\mathbf p_{r,t},\mathbf u_{r,t},\boldsymbol\theta_t)$.
The pelvis position $\mathbf p_{r,t}\in\mathbb R^3$, scalar-first unit
quaternion $\mathbf u_{r,t}\in\mathbb S^3$, and actuated joint angles
$\boldsymbol\theta_t\in\mathbb R^{29}$ together account for 36 scalar values per frame.

\paragraph{Whole-body trajectories.}
Recordings that already use the canonical skeleton,
including compatible HIW-500 sequences, require only joint reordering
and resampling. Retargeting from another skeleton additionally requires
corresponding body landmarks. The H1 conversion uses calibrated wrist
endpoints after floor alignment, while the GR1 conversion uses arm and
waist correspondences. In EgoDex, recovered foot positions define the
support plane for the SMPL~\citep{loper2015smpl}
or SMPL-X~\citep{pavlakos2019smplx} trajectory
before retargeting with GMR~\citep{araujo2025gmr}. Where a motion
library supplies a floor or simulator ground plane, that plane provides
the support reference.

\paragraph{Mapping observed endpoints.}
\textcolor{black}{The reference for endpoint displacement depends on how
the source records motion.} Xperience-10M provides the positions of both
SMPL-X wrists relative to the pelvis. \textcolor{black}{In RoboTwin,}
TCP displacement from \textcolor{black}{the} initial position
\textcolor{black}{is aligned, scaled, and applied} to the corresponding
neutral \textcolor{black}{endpoint on the canonical skeleton}.
TienKung-Sim \textcolor{black}{uses the displacement from the camera
origin to each recorded endpoint}, expressed in source workspace
coordinates and scaled \textcolor{black}{to the canonical skeleton}.
\textcolor{black}{Both fixed-base conversions} use a standing reference.

\textcolor{black}{When the wrist origins correspond directly, the
measured quantity is the wrist displacement from the source root.}
Let $e=s$ denote the source and $e=h$ the canonical humanoid.
\textcolor{black}{The root pose} $(R^e_{r,t},\mathbf p^e_{r,t})$
\textcolor{black}{is expressed} in the respective trajectory frame.
\textcolor{black}{With aligned local root axes,} the source wrist
position $\mathbf p^s_{w,t}$ \textcolor{black}{maps to the canonical
wrist target according to}
\begin{equation}
  \begin{alignedat}{2}
    &\mathbf d_t^s
      &&=(R^s_{r,t})^\top
        (\mathbf p^s_{w,t}-\mathbf p^s_{r,t}),\\
    &\mathbf p^\star_{w,t}
      &&=\mathbf p^h_{r,t}+R^h_{r,t}(\alpha\mathbf d_t^s),
  \end{alignedat}
  \label{eq:source-wrist-position-target}
\end{equation}
\textcolor{black}{where $\mathbf d_t^s$ is the wrist displacement
in source root coordinates and the scale $\alpha$ converts this
displacement to the canonical scale. Height-based mappings use}
the ratio of \textcolor{black}{the canonical reference length to the
corresponding source measurement}. \textcolor{black}{Other mappings
use} a fixed workspace scale. For conversions that use a virtual
\textcolor{black}{source} root below a calibrated camera, its vertical offset in source units is
the canonical root-to-head height divided by $\alpha$.

\textcolor{black}{Mapping a registered TCP pose also requires the tool
offset and the hand orientation convention.} Let $T^e_{A,B}$
denote the pose of frame $B$ in frame $A$. We use $W_e$ for the
trajectory frame, $r$ for the root \textcolor{black}{frame (the source root frame for $e=s$ and the canonical pelvis frame for $e=h$)}, $b$ for the registered wrist or
flange, and $\tau$ for the TCP. For each hand, the columns of $B^e$ are
the unit \textcolor{black}{hand-forward axis}, the orthogonal palm
normal, and their cross product, expressed in that hand's TCP frame.
The mapped TCP pose and the corresponding canonical endpoint pose are
\begin{equation}
  \begin{alignedat}{2}
    &T^h_{W_h,\tau}
      &&=T^h_{W_h,r}\,\mathcal M_\alpha\!\left(
        (T^s_{W_s,r})^{-1}T^s_{W_s,b}T^s_{b,\tau}
        \right),\\
    &\mathcal M_\alpha([R,\mathbf p])
      &&=[R B^s(B^h)^\top,\,\alpha\mathbf p],\\
    &T^h_{W_h,b}
      &&=T^h_{W_h,\tau}(T^h_{b,\tau})^{-1},
  \end{alignedat}
  \label{eq:hh-observed-motion-mapping}
\end{equation}
\textcolor{black}{where $\alpha$ scales} the root-relative
TCP displacement. \textcolor{black}{The product $B^s(B^h)^\top$ aligns}
the orientation conventions, and \textcolor{black}{applying the inverse
canonical tool offset recovers the wrist or flange pose} from the
mapped TCP.

\paragraph{Base motion and completion.}
\textcolor{black}{When manipulation is performed from a moving base,
the mapped wrist trajectory describes only part of the recorded
motion.} For wheeled RoboCasa Arm, planar base motion constrains the
\textcolor{black}{canonical} pelvis and synchronized, base-relative TCP
poses constrain the active wrist. \textcolor{black}{Applying both
constraints retains the timing of the reach relative to the motion of
the base. Navigation recordings from} GO2 and R2R-PE \textcolor{black}{supply
only} a planar root path and heading \textcolor{black}{as geometric
constraints}. A standing reference sets the pelvis height,
\textcolor{black}{leaving the stepping pattern and arm motion
unspecified}.

Given the root or wrist constraints available in each recording, we use
a motion completion model~\citep{zhao2026ardy} to estimate the motion of
the unobserved joints and construct a whole-body trajectory on the
canonical skeleton. Wrist position constraints refer to
the origins of the calibrated wrist frames. \textcolor{black}{A mapped
orientation target, when available, also constrains the wrist
orientation. Language can supplement these geometric conditions or
provide the sole condition for generation.} A walking instruction can
accompany the root path. For text-only examples, we generate motion
offline from the description and retain it as a language condition for
the resulting training windows.
\textcolor{black}{For trajectories with geometric targets, the density
of the generation constraints can differ from that of the source
measurements.} In the sparse configuration, the model receives waypoints
sampled from the mapped trajectories. For long sequences and mobile
manipulation, we generate overlapping segments and condition each new
segment on the preceding motion.

\paragraph{Trajectory refinement.}
\textcolor{black}{When a recording supplies geometric targets, the generated
trajectory $\hat{x}_{1:T}$
\textcolor{black}{provides the initial configuration sequence
for refinement against the mapped measurements}. Refinement uses} the full sequence of
mapped targets, including frames between sampled waypoints.
\textcolor{black}{The choice of free coordinates determines how the
trajectory can adjust to these targets.} Fixed-root refinement adjusts
the waist and arms while holding the root and legs at their reference
trajectories. Whole-body refinement also allows the root and legs to
move under root, foot, and endpoint constraints. \textcolor{black}{In
both cases, the link geometry remains fixed and the applicable joint
limits are enforced.}

The objective tracks the available root and TCP targets, penalizes
deviations from the generated world-frame foot positions, and
discourages self-collision. Additional terms penalize deviations from
$\hat{x}_{1:T}$ and regularize first- and second-order temporal
differences. \textcolor{black}{The endpoint tracking terms compare
the mapped targets with the poses realized by forward kinematics.}
For an active TCP $\tau$, FK gives its position
$\mathbf p_{\tau,t}(x_t)$ and orientation $R_{\tau,t}(x_t)$.
Given the mapped targets $\mathbf p^\star_{\tau,t}$ and
$R^\star_{\tau,t}$ in the same frame, the optimizer computes
the residuals for the available measurements as
\begin{equation}
  \begin{alignedat}{2}
    &\mathbf r_{p,\tau,t}
      &&=D_{\delta_p}\!\left(
        \mathbf p_{\tau,t}(x_t)-\mathbf p^\star_{\tau,t}
        \right),\\
    &\mathbf r_{R,\tau,t}
      &&=D_{\delta_R}\!\left(
        \operatorname{\textbf{Log}}\!\left(
        (R^\star_{\tau,t})^\top R_{\tau,t}(x_t)
        \right)\right),
  \end{alignedat}
  \label{eq:hh-tcp-refinement}
\end{equation}
where \(\operatorname{\textbf{Log}}\) returns the rotation vector.
\textcolor{black}{For} $\mathbf v\ne0$, the \textcolor{black}{dead-zone}
function
$D_\delta(\mathbf v)=\max(1-\delta/\|\mathbf v\|_2,0)\mathbf v$,
with $D_\delta(0)=0$, \textcolor{black}{retains the portion of the
discrepancy beyond the corresponding tolerance}. The solver applies
the soft-$L_1$ penalty to each residual component.

\paragraph{Kinematic validation.}
\textcolor{black}{Before resampling, each converted trajectory is
evaluated at its native frame rate. This preserves the time interval
over which frame-to-frame changes are assessed. Joint angles are
compared with the limits in the canonical robot, and continuity
is evaluated using} raw joint-angle differences and the geodesic angle
between \textcolor{black}{consecutive} root orientations.
\textcolor{black}{Depending on the conversion procedure, validation
also covers} finite state values, valid rotations, and preservation of
components held fixed during conversion.
\textcolor{black}{Each conversion release specifies which criteria
an episode must satisfy to be retained. This distinction matters for
self-collision.} Where self-collision checks are enabled,
\textcolor{black}{penetration is measured} between designated link pairs.
The collision policy for that procedure determines whether a flagged
penetration excludes the episode.

\paragraph{Tracking the observed motion.}
For accepted trajectories, \textcolor{black}{comparison with the mapped
source targets quantifies how closely the conversion preserves the
observed motion. In manipulation recordings, this comparison requires
the measured and realized positions to refer to the same physical
point.} Each dataset uses a fixed evaluation point, either the wrist
origin or a point \textcolor{black}{at a specified offset} along the
local wrist-forward axis. \textcolor{black}{At matched timestamps,
position error is} the Euclidean distance between the \textcolor{black}{final}
FK position and its mapped target in a common reference frame. Position
evaluation covers every accepted trajectory with a TCP position target.
Where \textcolor{black}{a corresponding source orientation is observed,
orientation error is} the geodesic angle between the aligned endpoint
frames. \textcolor{black}{Both metrics use the full discrepancy \textcolor{black}{at each matched timestamp}, including deviations within the tolerances used during
refinement.}

For GO2 and R2R-PE, \textcolor{black}{the corresponding comparison uses
the measured planar root position and heading}. These measurements
quantify agreement at the observed endpoints or along the observed root
path. Motion at unobserved joints remains an estimate.
\textcolor{black}{Controller replay, when available, provides a separate
comparison between the executed motion and the converted reference.}

\paragraph{Future-motion targets and spatial conditioning.}
\textcolor{black}{Once a canonical trajectory passes validation, it is
resampled at the rate required for the shared whole-body motion
representation}~\citep{luo2026sonic}. \textcolor{black}{A fixed mapping
converts the full trajectory into a sequence of motion latents.}
We standardize each latent coordinate using statistics computed over the
pretraining corpus. Let
$\tilde{\boldsymbol{\ell}}_{n,j} \in \mathbb{R}^{d_{\mathrm{body}}}$
denote the resulting latent vector at step $j$ of trajectory $n$.
For a window whose first prediction step is $k$, the target is
\begin{equation}
  \mathbf{z}_{n,k} =
  \begin{bmatrix}
    \tilde{\boldsymbol{\ell}}_{n,k}^{\top} \\
    \vdots \\
    \tilde{\boldsymbol{\ell}}_{n,k+H-1}^{\top}
  \end{bmatrix}
  \in \mathbb{R}^{H \times d_{\mathrm{body}}},
  \label{eq:hh-target-construction}
\end{equation}
where $H=32$ is the prediction horizon in steps and
$d_{\mathrm{body}}=64$ is the latent dimension. We retain windows with a canonical body state
and a complete future segment.

\textcolor{black}{We refer to the spatial targets used to condition future-motion prediction as \emph{motion points}.} For windows conditioned on \textcolor{black}{motion points}, we compute the positions of
the designated body points by forward kinematics and express them in
the pelvis frame. The target $\mathbf{z}_{n,k}$ stays fixed across the
\textcolor{black}{input} configurations described in Section~\ref{sec:hh-stage-i}.

\subsection[Policy Pretraining]{\textcolor{black}{Policy Pretraining}}
\label{sec:hh-stage-i}

\paragraph[Input Configurations and Masking.]{\textcolor{black}{Input Configurations and Masking.}}
\label{sec:masked-input}
\textcolor{black}{\textcolor{black}{During \mbox{System~1} pretraining, different input
configurations specify} which available inputs to retain and
which to mask.} \textcolor{black}{Within} a given training window, the
\textcolor{black}{future-motion target} remains
\textcolor{black}{fixed} across configurations. For \textcolor{black}{a manipulation} demonstration, \textcolor{black}{one configuration retains images, a language instruction, and} the \textcolor{black}{available body state, while another retains} body state and \textcolor{black}{motion points} \textcolor{black}{expressed in the pelvis frame}. \textcolor{black}{Whole-body} reference \textcolor{black}{trajectories without images} can \textcolor{black}{also provide training examples for} the latter configuration.
The vision--language backbone encodes the available images and \textcolor{black}{language} instruction, while the action \textcolor{black}{expert} receives the available body state and \textcolor{black}{the motion points} \textcolor{black}{defined in Section~{\hypersetup{linkcolor=black}\ref{sec:canonical-skeleton}}} through separate \textcolor{black}{input} projections. For a text-to-motion window, the temporal offset identifies which part of the described trajectory to predict. \textcolor{black}{Only inputs retained after the masking steps below are used to condition future-motion prediction.}
For each window, we sample
\textcolor{black}{one of four input configurations}
and retain only the
\textcolor{black}{specified inputs available for that window}.
\textcolor{black}{We then independently sample whether to mask
the body state, if it has been retained.}
The future-motion target $\mathbf z_{n,k}$
\textcolor{black}{remains unchanged by configuration-based
input masking and independent body-state masking.}

\paragraph{Flow-matching objective.}
\label{sec:flow-objective}
We pretrain \mbox{System~1} by conditional flow matching~\citep{lipman2023flowmatching,liu2023rectifiedflow} \textcolor{black}{in the shared motion latent space}. For a sampled window $i=(n,k)$, let $\mathbf z_i=\mathbf z_{n,k}$ and let $\widetilde{\mathbf c}_i$ denote \textcolor{black}{the conditioning inputs retained after configuration-based input masking and independent body-state masking}. We draw Gaussian noise $\boldsymbol\epsilon_i\sim\mathcal N(\mathbf 0,\mathbf I)$ of the same shape as $\mathbf z_i$. At flow time $t$, the interpolated \textcolor{black}{latent sequence} and target velocity are
\begin{equation}
  \mathbf x_{i,t}=(1-t)\boldsymbol\epsilon_i+t\mathbf z_i,
  \qquad
  \mathbf v_i^\star=\mathbf z_i-\boldsymbol\epsilon_i,
  \qquad
    t\in[0,1]\textcolor{black}{.}
  \label{eq:flow}
\end{equation}
\textcolor{black}{Given} the interpolated latent sequence
$\mathbf x_{i,t}$, the flow time $t$, and the retained
conditioning inputs $\widetilde{\mathbf c}_i$,
\textcolor{black}{the policy estimates the corresponding
flow velocity}.
\textcolor{black}{Averaging the squared velocity error} over the $H$
steps and $d_{\mathrm{body}}$ \textcolor{black}{latent dimensions}
\textcolor{black}{gives the training objective}
\begin{equation}
  \mathcal L_{\mathrm{motion}}
  = \mathbb E\!\left[
      \frac{1}{d_{\mathrm{body}}H}
      \left\|
        \mathbf v_\theta(\mathbf x_{i,t},t,\widetilde{\mathbf c}_i)
        -\mathbf v_i^\star
      \right\|_F^2
    \right],
  \label{eq:motion-flow}
\end{equation}
where the expectation is taken over windows, \textcolor{black}{input configurations, independent body-state masks}, noise, and flow time. Directly recorded, retargeted, and completed trajectories all contribute to this loss in the same motion representation. \textcolor{black}{The mapping from canonical trajectories to motion
latents remains fixed throughout \mbox{System~1} pretraining.}

\section{\mbox{HERON-E0} Framework}
\label{sec:system}

\subsection{Overview}
\label{sec:system-overview}

\begin{figure}[!ht]
\centering
\captionsetup{skip=4pt}
\ifheronPDF
    \includegraphics{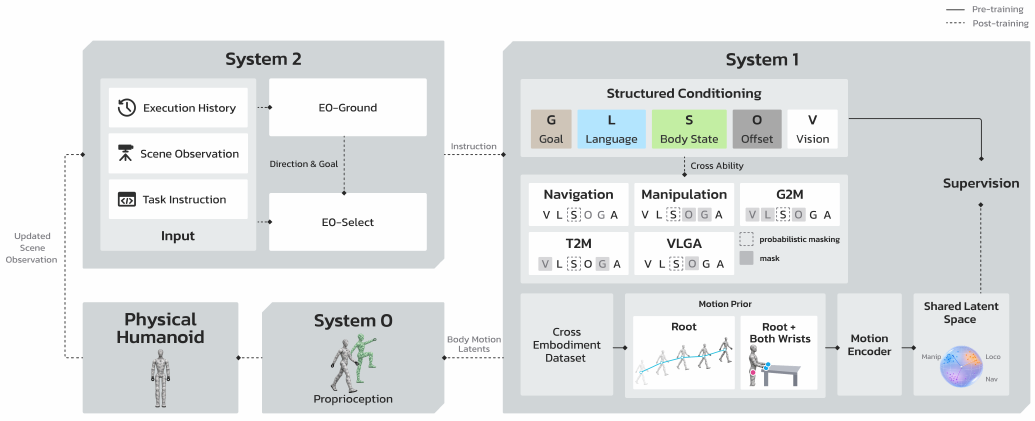}%
  \else
    \includegraphics[width=\linewidth]{fig/paper/WBS-2.pdf}%
  \fi
\caption{\textbf{\mbox{HERON-E0} framework.}
We pretrain \mbox{System~1} on task demonstrations and whole-body
locomotion trajectories to predict future motion in a shared
whole-body motion representation, then fine-tune the policy
on target-robot demonstrations.
Within \mbox{System~2}, \mbox{E0-Ground} predicts a metric 3D interaction
point and an interaction direction. \mbox{E0-Select} uses these
spatial cues and task progress to select the next subtask.
During execution, \mbox{System~1} receives the corresponding
subtask instruction and an optional spatial goal derived
from the predicted interaction point.
On the physical humanoid, \mbox{System~1} predicts whole-body
motion latents, and \mbox{System~0} tracks the motion they encode.}
\label{fig:interfaces}
\end{figure}

Figure~\ref{fig:interfaces} shows how \textbf{\mbox{HERON-E0}} combines
interaction grounding and subtask selection
(Section~\ref{sec:spatial-progress-method}) with the pretrained
\mbox{System~1} loco-manipulation policy (Section~\ref{sec:method}).
We pretrain \mbox{System~1} on task trajectories and whole-body
locomotion trajectories of the kind used to train low-level
motion trackers.
Both sources supervise future-motion prediction in a shared whole-body motion representation. This pretraining equips the model with foundational manipulation, locomotion, and navigation capabilities, enabling it to coordinate movement and object interaction within a unified policy. Depending on the target platform, \mbox{System 1} produces native robot actions or whole-body motion latents. \mbox{System 0} then tracks the body motion encoded by the latent.

At execution time, \mbox{System~1} generates actions conditioned on either the overall task instruction or a subtask instruction from \mbox{System~2}. Given a language query specifying the intended operation and its target object or part, \textbf{\mbox{E0-Ground}} predicts a metric 3D interaction point and an interaction direction from one or more ordered RGB views. A subtask instruction that specifies the operation and target can serve directly as the query. When the next subtask depends on task progress, \textbf{\mbox{E0-Select}} uses the predicted point and direction, together with the task goal, current scene observation, and execution history, to select a subtask whose prerequisites are met. As in Hi Robot~\citep{shi2025hirobot}, the task layer passes the selected subtask to \mbox{System~1} as a language instruction. For policies fine-tuned with spatial goals, the spatial goal interface transforms the predicted point from the first view's camera frame into the robot base frame and maps it to the goal representation used during fine-tuning. \mbox{System~1} receives this goal alongside the subtask instruction. After each subtask attempt, the task layer uses the latest scene observation to assess task progress, as in Inner Monologue~\citep{huang2023innermonologue}. It then decides whether to continue the current subtask, update its spatial goal, or proceed to the next interaction.

Section~\ref{sec:foundation-model} describes the loco-manipulation
policy and the actions it predicts on each platform.
Section~\ref{sec:grounded-interface} describes how the policy
receives spatial goals and how the task layer updates them
during execution.

\subsection{Loco-Manipulation Policy}
\label{sec:foundation-model}

\mbox{System~1} generates action sequences conditioned on a task or subtask
instruction, current visual observations, and the available body state.
We pretrain the policy to predict future motion in a shared \textcolor{black}{whole-body motion} representation, then fine-tune it on target-robot demonstrations to predict the actions used at execution.

\begin{figure}[!ht]
  \centering
  \captionsetup{skip=4pt}
  \ifheronPDF
    \includegraphics{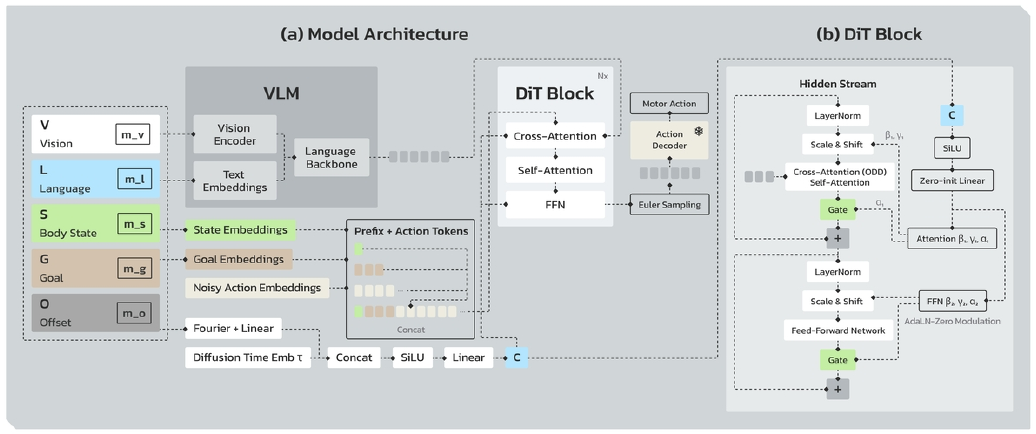}%
  \else
    \includegraphics[width=\linewidth]{fig/paper/WBS-3.pdf}%
  \fi
  \caption{\textbf{System~1 architecture in \mbox{HERON-E0}.}
  \textbf{(a)} The vision--language backbone encodes RGB observations
  and language instructions into context tokens. Separate projections
  map the body state and goal, when available, to prefix tokens
  that precede the noisy action tokens.
  \textbf{(b)} The action expert alternates between cross-attention
  to the context tokens and self-attention over the prefix and
  action tokens. AdaLN-Zero modulates the attention and feed-forward
  blocks using the flow time and, for text-to-motion examples,
  the temporal offset of the prediction window.}
  \label{fig:vlga_architecture}
\end{figure}

\paragraph{Architecture.}
The \mbox{System~1} policy consists of a vision--language backbone and a flow-matching action expert implemented as a diffusion
transformer~\citep{peebles2023dit}
(Figure~\ref{fig:vlga_architecture}). The backbone
encodes the available RGB observations and language description into a sequence
of context tokens. The action expert attends to these tokens. Separate input projections encode the body state and spatial goal when available. It generates a sequence whose output representation is
defined by the pretraining objective or the target robot's control interface.

\paragraph{Future-motion supervision.}
During pretraining, each target is a latent sequence representing future motion on a canonical humanoid skeleton. We retarget whole-body trajectories from other skeletons to the canonical humanoid skeleton. For a source that provides only end-effector or base
motion, the measured trajectory constrains the corresponding \textcolor{black}{wrist} or root.
\textcolor{black}{Given these constraints, a} motion completion model \textcolor{black}{estimates the motion of the unobserved joints}. A fixed mapping then converts each canonical trajectory to a latent sequence, from which we extract the future segment for each training window. The target for each window remains fixed as we sample \textcolor{black}{input configurations}.
The same segment can therefore supervise prediction under different combinations
of observations and task cues. Sections~\ref{sec:data-processing} and~\ref{sec:hh-stage-i} describe target construction and the training objective, respectively.

\paragraph{Cross-embodiment deployment.}
For each target robot, we initialize the policy with the
pretrained parameters of \textbf{\linebreak[4]\mbox{HERON-E0}} and then fine-tune
\textcolor{black}{the full policy} on demonstrations from that
robot to predict action sequences in the representation used
at execution. On RoboCasa-GR1, the policy predicts native
robot actions. On HUMANO and the physical humanoid, \textcolor{black}{the policy predicts a latent sequence for whole-body motion}. The corresponding low-level controller tracks the motion encoded by these latents.

\subsection{Spatial Goal Interface}
\label{sec:grounded-interface}
\label{sec:midlevel-interface}

For spatially guided execution, \mbox{System~1} receives a subtask instruction together with a spatial goal derived from the 3D interaction point predicted by \textbf{\mbox{E0-Ground}}.

\paragraph{Interaction grounding.}
The grounding query is a language description of the intended action and its target object or part; a subtask instruction that specifies both can serve directly as this query.
Given the query and one or more ordered RGB views, \textbf{\mbox{E0-Ground}} predicts a metric 3D interaction point and an interaction direction.
The first view defines the reference camera frame, and the model expresses the point's coordinates in meters in that frame.
An auxiliary view can reveal an interaction site that is occluded in the reference view or lies outside its field of view.
Sections~\ref{sec:spatial-task} and~\ref{sec:spatial-data} describe the grounding task and the construction of its 3D training targets, respectively.

\paragraph{Policy conditioning.}
As specified in Eq.~\eqref{eq:hh-spatial-goal},
the spatial goal interface uses camera-to-base calibration
to transform the predicted interaction point from the
reference camera frame into the robot's base frame and then maps it to the goal representation used during policy fine-tuning---incorporating the current robot state when required.
The vision--language backbone encodes the subtask instruction and current RGB observations, while the action expert receives the resulting spatial goal through the separate input projection described in Section~\ref{sec:foundation-model}.
This decoupling allows \textbf{\mbox{E0-Ground}} to operate in a single output frame across tasks while each downstream policy receives the goal in the representation it expects.

\paragraph{Goal updates.}
When the next subtask depends on task progress, \textbf{\mbox{E0-Ground}} supplies the predicted 3D interaction point and interaction direction to \textbf{\mbox{E0-Select}}.
Using these spatial cues together with the overall task goal, current scene observation, and execution history, \textbf{\mbox{E0-Select}} selects a subtask whose prerequisites are met, and the task layer passes the corresponding subtask instruction to \mbox{System~1}.
After each subtask attempt, the task layer uses the latest scene observation to decide whether to continue the current subtask or proceed to the next interaction; if the current subtask continues, it can update the spatial goal using the latest RGB views.
Section~\ref{sec:interaction-selection} describes how we train \textbf{\mbox{E0-Select}} to select the next subtask.

\providecommand{\reporttodo}[1]{\textit{[TBD: #1]}}

\section{Results}
\label{sec:all-experiments}
\label{sec:exp-setup}
\label{sec:experiment-settings}

\textcolor{black}{The shared whole-body motion representation
in \textbf{\mbox{HERON-E0}} enables \mbox{System~1} to learn from
heterogeneous human and robot motion data at scale.
Our experiments examine the scalability of motion pretraining
and the ability of the same pretrained policy to support
diverse downstream tasks. We further evaluate the role of
spatial goals in guiding the execution of language-conditioned
whole-body skills.}

\textcolor{black}{We first examine how the pretraining data mixture
affects success rates on five real-world loco-manipulation tasks.
In a separate RoboCasa-GR1 simulation experiment, we compare policies with and
without motion pretraining under two fine-tuning strategies. We then
examine how future-motion prediction error on held-out trajectories
changes as the amount of pretraining data increases to approximately
10{,}000 hours (Section~\ref{sec:hetero-scale}).
We fine-tune the pretrained \textbf{\mbox{HERON-E0}} \mbox{System~1} policy for
simulated manipulation, real-world navigation, whole-body motion
generation, and real-world loco-manipulation.
Our real-world loco-manipulation experiments examine
how the pretrained policy adapts to two humanoid platforms
and how motion pretraining affects task success and data
efficiency (Section~\ref{sec:motion-experiments}).}

\textcolor{black}{The doll-pickup experiment tests the effect of the
spatial goal by comparing success rates with and without it under the
same policy, scene, and subtask instruction. We evaluate
\textbf{\mbox{E0-Ground}} on 3D interaction point localization using
\textbf{\mbox{AFFORA-Bench}}. For \textbf{\mbox{E0-Select}}, we report accuracy on
the four-option questions in MomaGraph-Bench, including questions
about action order and target selection
(Section~\ref{sec:component-evaluation}). Finally, ablations on
RoboCasa-GR1 examine how the future-motion prediction target and
the conditioning strategy used during pretraining affect downstream
performance (Section~\ref{sec:ablation-studies}).}

\subsection{Training Recipe and Data Scaling}
\label{sec:hetero-scale}
\label{sec:experience-results}

\subsubsection{Data Mixture}
\label{sec:composition-results}
\label{sec:supp-composition-sens}
\label{sec:supp-claim-scope}

\textcolor{black}{To assess how the pretraining data mixture
affects downstream task success, we vary the sampling ratio
of robot motion to egocentric human motion (Robot:Ego).
For each ratio, we pretrain \mbox{System~1} on 300 hours of motion
data and fine-tune the resulting policy on target-robot
demonstrations.}

\textcolor{black}{We evaluate each fine-tuned \textbf{\mbox{HERON-E0}} policy
on five real-world loco-manipulation tasks, with ten trials per task.
\hyperref[tab:real-data-mixture]{Table~\ref*{tab:real-data-mixture}}
reports the success rate for each task and the unweighted
mean across all five tasks.}

\colorlet{HeroInk}{heronCharcoal}
\definecolor{HeroRule}{HTML}{6D7175}
\colorlet{HeroTop}{heronBlue}
\colorlet{HeroRunner}{heronBlue!30}
\newcommand{\HeroTable}{%
  \centering\color{black}%
  \captionsetup{position=top,skip=6pt,font=small,
    labelfont={bf,color=reportblue},justification=raggedright,singlelinecheck=false}%
  \small
  \setlength{\tabcolsep}{3pt}%
  \renewcommand{\arraystretch}{1.13}%
  \setlength{\heavyrulewidth}{0.78pt}%
  \setlength{\lightrulewidth}{0.35pt}%
  \setlength{\cmidrulewidth}{0.35pt}%
  \setlength{\aboverulesep}{2.4pt}%
  \setlength{\belowrulesep}{2.4pt}%
  \arrayrulecolor{HeroRule}%
}
\newcommand{\HeroHead}[1]{\textcolor{HeroInk}{\textbf{#1}}}
\newcommand{\HeroWide}[2]{\makebox[#1\linewidth][c]{\HeroHead{#2}}}
\newcommand{\HeroModel}[1]{\textcolor{HeroInk}{\textbf{#1}}}
\newcommand{\HeroMarkWidth}{3.35em}
\newcommand{\HeroMark}[2]{%
  \begingroup\setlength{\fboxsep}{0pt}%
  \colorbox{#1}{\makebox[\HeroMarkWidth][c]{\rule[-2.6pt]{0pt}{9.6pt}#2}}%
  \endgroup}
\newcommand{\HeroBest}[1]{\HeroMark{HeroTop}{\textbf{#1}}}
\newcommand{\HeroNext}[1]{\HeroMark{HeroRunner}{\underline{#1}}}

\begin{table}[H]
  \HeroTable
  \caption{\textbf{Effect of the pretraining data mixture on real-world loco-manipulation success rates (\%).}
  Robot:Ego gives the relative sampling probabilities of robot motion and egocentric human motion.
  We run ten trials per task for each sampling ratio.
  Reaching the black box requires obstacle avoidance.
  \emph{Mean} is the unweighted mean across the five tasks.
  In each column, bold numbers with blue shading mark the highest success rate, and underlined numbers with lighter blue shading mark the second highest. Ties share the same formatting.}
  \label{tab:real-data-mixture}
  \begin{tabular*}{\linewidth}{@{\extracolsep{\fill}}lcccccc@{}}
    \toprule
        \HeroHead{Robot:Ego} &
    \HeroHead{Mean} &
    \HeroHead{\shortstack{Reach the\\black box}} &
    \HeroHead{\shortstack{Place the doll\\in the basket}} &
    \HeroHead{\shortstack{Place the basket\\on the table}} &
    \HeroHead{\shortstack{Discard the\\trash}} &
    \HeroHead{\shortstack{Place the flowers\\in the vase}} \\
    \midrule
    $1{:}8$ & 60.0 & \HeroNext{80.0} & 70.0
        & 60.0 & 40.0 & 50.0 \\
    $1{:}4$ & 58.0 & 70.0 & 60.0
        & 70.0 & 50.0 & 40.0 \\
    $1{:}2$ & 66.0 & \HeroNext{80.0} & 60.0
        & \HeroNext{80.0} & 60.0 & 50.0 \\
    $1{:}1$ & 70.0 & \HeroNext{80.0} & 60.0
        & \HeroNext{80.0} & \HeroNext{70.0} & \HeroNext{60.0} \\
    $2{:}1$ & 72.0 & \HeroNext{80.0} & 70.0
        & \HeroNext{80.0} & \HeroNext{70.0} & \HeroNext{60.0} \\
    $4{:}1$ & \HeroBest{84.0} & \HeroBest{90.0} & \HeroBest{90.0}
        & \HeroBest{90.0} & \HeroBest{80.0} & \HeroBest{70.0} \\
    $8{:}1$ & \HeroNext{78.0} & \HeroBest{90.0} & \HeroNext{80.0}
        & \HeroBest{90.0} & \HeroNext{70.0} & \HeroNext{60.0} \\
    \bottomrule
  \end{tabular*}
  \arrayrulecolor{black}
\end{table}

\textcolor{black}{Among the seven sampling ratios evaluated,
the policy pretrained with a Robot:Ego ratio of $4{:}1$
achieves the highest mean success rate of 84.0\%
across the five real-world loco-manipulation tasks.
This corresponds to gains of 14.0 and 24.0 percentage points
over the $1{:}1$ and $1{:}8$ settings, respectively.
Further increasing the sampling ratio to $8{:}1$ yields
a mean success rate of 78.0\%.
With 300 hours of pretraining data, all three ratios that
favor robot motion ($2{:}1$, $4{:}1$, and $8{:}1$) yield
higher mean success rates than equal sampling
($1{:}1$).}

\FloatBarrier

\subsubsection{Fine-Tuning Strategies}
\label{sec:posttrain-strategies}
\label{sec:transfer-diag}
\label{sec:supp-transfer}
\label{sec:transfer-adaptation}

We next examine how motion pretraining affects task success
under two fine-tuning strategies on
\mbox{RoboCasa-GR1}~\citep{nasiriany2024robocasa,bjorck2025grootn1}.
For each strategy, we fine-tune \textbf{\mbox{HERON-E0}}
and a baseline without motion pretraining on RoboCasa-GR1
demonstrations. All four configurations use the same
vision--language backbone architecture.

\textcolor{black}{In the \emph{Action expert} setting, we fine-tune
only the diffusion transformer that implements the action expert
(\hyperref[sec:foundation-model]{Section~\ref*{sec:foundation-model}}).
All other parameters, including those of the vision--language
backbone, remain frozen. In the \emph{Full policy} setting,
we update all parameters of the \mbox{System~1} policy.}

\begin{table}[t]
  \HeroTable
  \caption{\textbf{RoboCasa-GR1 success rates (\%) with and without motion pretraining.}
  We fine-tune either the action expert alone or the entire
  \mbox{System~1} policy.
  Each entry reports the result for a single seed.
  The highest success rate across all four configurations is shown in
  bold with blue shading.}
  \label{tab:cmp-posttrain}
  \label{tab:supp-transfer}
  \begin{tabular*}{\linewidth}{@{\extracolsep{\fill}}lcc@{}}
    \toprule
    \HeroHead{Motion pretraining} & \multicolumn{2}{c}{\HeroHead{Fine-tuning strategy}} \\
    \cmidrule(lr){2-3}
     & \HeroWide{0.245}{Action expert} & \HeroWide{0.245}{Full policy} \\
    \midrule
    Without
  & \textcolor{black}{32.6}
  & \textcolor{black}{47.7} \\
With
  & \textcolor{black}{45.7}
  & \HeroBest{\textcolor{black}{59.5}} \\
    \bottomrule
  \end{tabular*}
  \arrayrulecolor{black}
\end{table}

\textcolor{black}{\hyperref[tab:cmp-posttrain]{Table~\ref*{tab:cmp-posttrain}}
shows that motion pretraining improves task success under both
fine-tuning strategies. When we fine-tune only the action expert,
the success rate increases from \textcolor{black}{32.6}\%
to \textcolor{black}{45.7}\%, a gain of
\textcolor{black}{13.1} percentage points. With full-policy fine-tuning, it increases
from \textcolor{black}{47.7}\% to \textcolor{black}{59.5\%},
a gain of \textcolor{black}{11.8} percentage points.}

\textcolor{black}{Fine-tuning the full policy also yields higher
success rates than fine-tuning the action expert alone, both
with and without motion pretraining. Based on these results,
we initialize \mbox{System~1} from the motion-pretrained checkpoint
and fine-tune the full policy on target-robot demonstrations
for the subsequent manipulation experiments.}

\FloatBarrier

\subsubsection{Data Scaling}

\textcolor{black}{To examine how the amount of pretraining data affects
future-motion prediction error, we compare models pretrained on
datasets ranging from 100 to approximately 10{,}000 hours of recorded
motion (\hyperref[sec:source-preprocessing]{Section~\ref*{sec:source-preprocessing}}).}

\begin{figure}[htbp]
  \centering
  \includegraphics[
    width=\linewidth,
    keepaspectratio
  ]{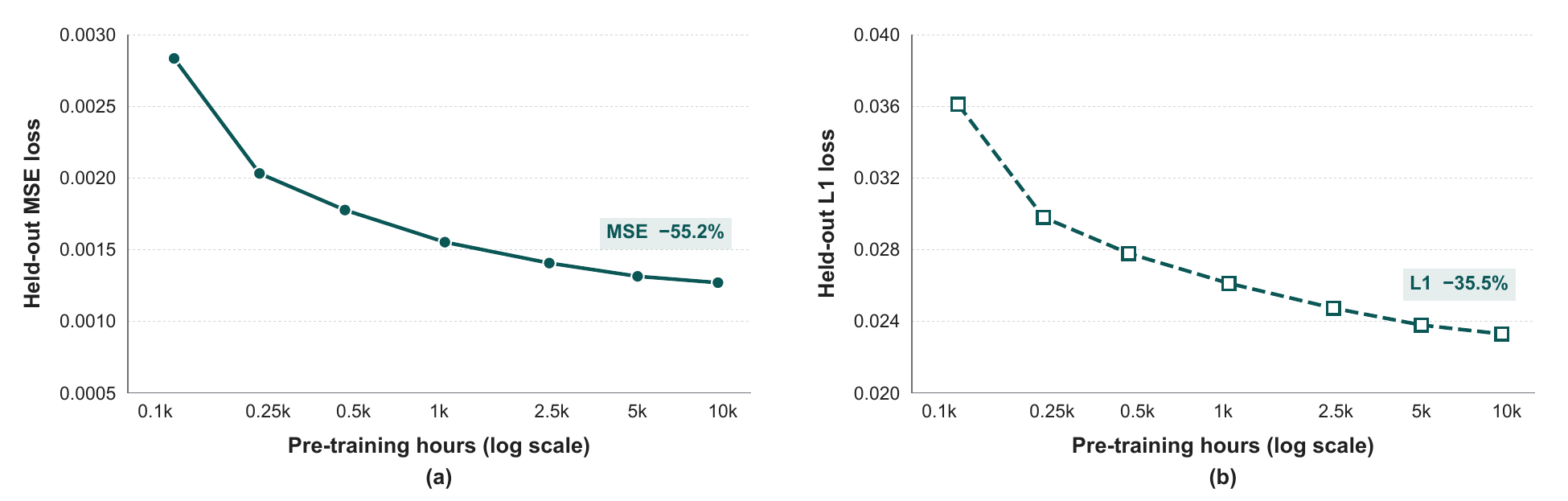}
  \caption{\textbf{Held-out motion prediction error as a function of pretraining data size.}
  Panels (a) and (b) show the mean squared error and the mean absolute
  error (labeled $L_1$), respectively. The horizontal axis shows hours
  of recorded motion on a logarithmic scale.}
  \label{fig:scaling-loss}
  \label{fig:scaling-hetero}
\end{figure}

\textcolor{black}{\hyperref[fig:scaling-loss]{Figure~\ref*{fig:scaling-loss}}
shows that both mean squared error (MSE) and mean absolute error
(MAE) on held-out trajectories decrease as the amount of pretraining
data increases. For both metrics, the absolute reduction is larger
from 100 to 1{,}000 hours than from 1{,}000 to 10{,}000 hours.}

\FloatBarrier

\subsection{Evaluation of the Loco-Manipulation Policy}
\label{sec:experiments}
\label{sec:motion-experiments}

All main evaluations of \textbf{\mbox{HERON-E0}} in this section use the
same \mbox{System~1} checkpoint pretrained on approximately 10{,}000
hours of human and robot motion. We fine-tune the pretrained
policy for whole-body motion generation, simulated manipulation,
and real-world navigation and loco-manipulation.

We evaluate three real-world loco-manipulation tasks on the
\mbox{Noetix~N3} and five on the \mbox{Unitree~G1}.
For each G1 task, we fine-tune \textbf{\mbox{HERON-E0}}
and the baseline without motion pretraining
(Section~\ref{sec:transfer-adaptation}) on the same
target-robot demonstrations.
To assess data efficiency, we also fine-tune \textbf{\mbox{HERON-E0}}
on these five tasks and on RoboCasa-GR1 using half of the
available demonstrations while keeping the pretrained
initialization fixed.

\subsubsection{Manipulation}
\label{sec:downstream}

We evaluate how the pretrained \mbox{System~1} policy adapts to
two different control interfaces for simulated humanoid manipulation.
On RoboCasa-GR1, we fine-tune the policy to predict native robot
actions using a flow-matching loss in the robot's action space.
On HUMANO, we fine-tune the policy to predict whole-body motion
latents. The benchmark's SONIC controller~\citep{luo2026sonic}
tracks the motion encoded by these latents.

\paragraph{RoboCasa-GR1.}
We fine-tune a single \mbox{System~1} policy across all 24 RoboCasa-GR1
tasks~\citep{nasiriany2024robocasa,bjorck2025grootn1} to predict
native robot actions from the task instruction and visual observations.
The benchmark comprises two task families. In the 18 Pick-and-Place
tasks, the robot picks up an object from a source surface and places
it at the specified destination. In the six Place-and-Close tasks,
the robot places an object inside the target container and then
closes it.

\textcolor{black}{To characterize performance across different
manipulation scenarios, we group the 24 tasks by source
surface for Pick-and-Place and by target container for
Place-and-Close, yielding seven task groups.}

Table~\ref{tab:heron-gr1} compares \textbf{\mbox{HERON-E0}} with
five baselines on RoboCasa-GR1. Across the 24 tasks,
\textbf{\mbox{HERON-E0}} achieves the highest mean success rate
(\textcolor{black}{60.1}\%), 1.8 percentage points above
the strongest baseline, \mbox{ABot-M0} (58.3\%).

\begin{table}[htbp]
  \HeroTable
  \caption{\textbf{Task success rates (\%) on RoboCasa-GR1.}
  We group 18 Pick-and-Place tasks by source surface and six
  Place-and-Close tasks by target container.
  We average success rates within groups and over all 24 tasks (\emph{Mean}), weighting tasks equally.
  The two 41.8\,h runs each use 500 demonstrations per task.
  Bold model names identify our policies.
  In each column, bold numbers with blue shading mark the highest
  success rate, and underlined numbers with lighter blue shading
  mark the second highest. Ties share the same formatting.}
  \label{tab:heron-gr1}

  \setlength{\tabcolsep}{2.2pt}
  \begin{tabular*}{\linewidth}{
    @{\extracolsep{\fill}}lcccccccc@{}
  }
    \toprule
        & & \multicolumn{4}{c}{\HeroHead{Pick-and-Place}}
    & \multicolumn{3}{c}{\HeroHead{Place-and-Close}} \\
    \cmidrule(lr){3-6}
    \cmidrule(lr){7-9}

    \HeroHead{Model}
    & \HeroHead{Mean}
    & \HeroHead{Cutting Board}
    & \HeroHead{Placemat}
    & \HeroHead{Plate}
    & \HeroHead{Tray}
    & \HeroHead{Cabinet}
    & \HeroHead{Drawer}
    & \HeroHead{Microwave} \\
    \midrule

    Diffusion Policy~\citep{chi2023diffusionpolicy,bjorck2025grootn1} & 40.4
    & 35.3 & 28.5 & 39.0 & 39.4
    & 60.8 & 55.9 & 46.1 \\

    GR00T N1.7~\citep{nvidia2026grootn17,lee2026gla} & 44.5
    & 30.0 & 34.6 & 50.0 & 51.0
    & \HeroNext{67.5} & 52.5 & 42.5 \\

    DiT4DiT~\citep{dit4dit2026} & 50.8
    & 57.6 & 39.0 & 60.0 & 46.4
    & 45.0 & \HeroBest{63.0} & 43.0 \\

    $\pi_{0.5}$~\citep{black2025pi05,huang2026chunktrust} & 40.1
    & 37.6 & 37.5 & 38.5 & 40.0
    & 58.0 & 46.0 & 31.0 \\

    ABot-M0~\citep{yang2026abot} & 58.3
    & \HeroBest{61.6} & 51.0 & 58.0 & 56.8
    & \HeroBest{76.0} & \HeroNext{61.0} & 48.0 \\

    \midrule

    GR00T N1.7 (41.8\,h)~\citep{nvidia2026grootn17} & 35.6
    & 36.4 & 30.5 & 29.5 & 24.4
    & 57.0 & 46.0 & \HeroBest{52.0} \\

    \HeroModel{\mbox{HERON-E0} (41.8\,h)}
    & \HeroNext{58.9}
    & \HeroNext{59.6}
    & \HeroNext{55.5}
    & \HeroBest{67.0}
    & \HeroBest{61.2}
    & 63.0
    & 48.0
    & \HeroNext{49.0} \\

    \HeroModel{\mbox{HERON-E0}}
    & \HeroBest{60.1}
    & \HeroNext{59.6}
    & \HeroBest{60.0}
    & \HeroNext{66.5}
    & \HeroNext{58.8}
    & 67.0
    & 56.0
    & \HeroNext{49.0} \\

        \bottomrule
  \end{tabular*}
  \arrayrulecolor{black}
\end{table}

To assess data efficiency, we fine-tune the same pretrained
\mbox{System~1} checkpoint on half of the available demonstrations
(500 per task, 41.8\,h in total). Under this demonstration budget,
\textbf{\mbox{HERON-E0}} achieves a mean success rate of 58.9\%,
compared with 35.6\% for \mbox{GR00T~N1.7}.

Figure~\ref{fig:gr1-main-rollouts-a} shows successful rollouts of the
multitask policy on all six~\mbox{Place-and-Close} tasks.
Figure~\ref{fig:gr1-main-rollouts-b} shows the same policy completing
all 18~\mbox{Pick-and-Place} tasks.

\par\nobreak\vfill\nobreak
\begingroup
\ifheronPDF\captionsetup[figure]{width=0.80\linewidth}\fi

\begin{figure}[H]
  \centering
  \ifheronPDF
    \includegraphics{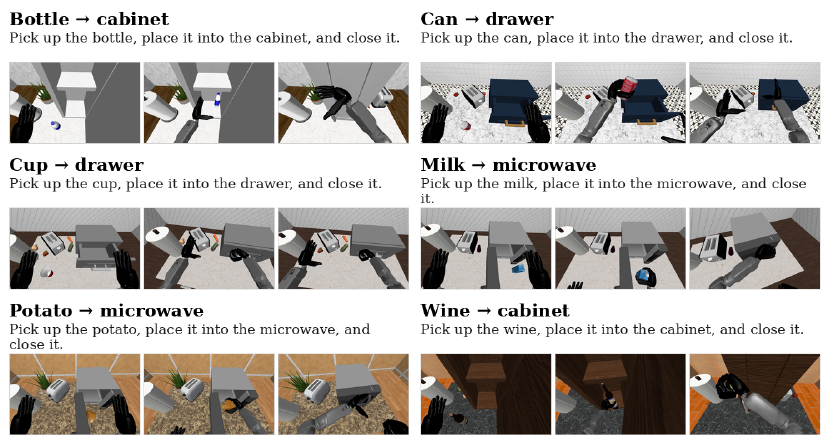}%
  \else
    \includegraphics[width=\linewidth]{fig/paper/gr1-place-and-close.pdf}%
  \fi
  \caption{\textbf{Place-and-Close on RoboCasa-GR1.}
  Each triplet shows the initial, intermediate, and final states
  of a successful \mbox{HERON-E0} rollout for one of the six tasks.}
  \label{fig:gr1-main-rollouts-a}
\end{figure}
\vfill

\begin{figure}[p]
  \centering
  \ifheronPDF
    \includegraphics{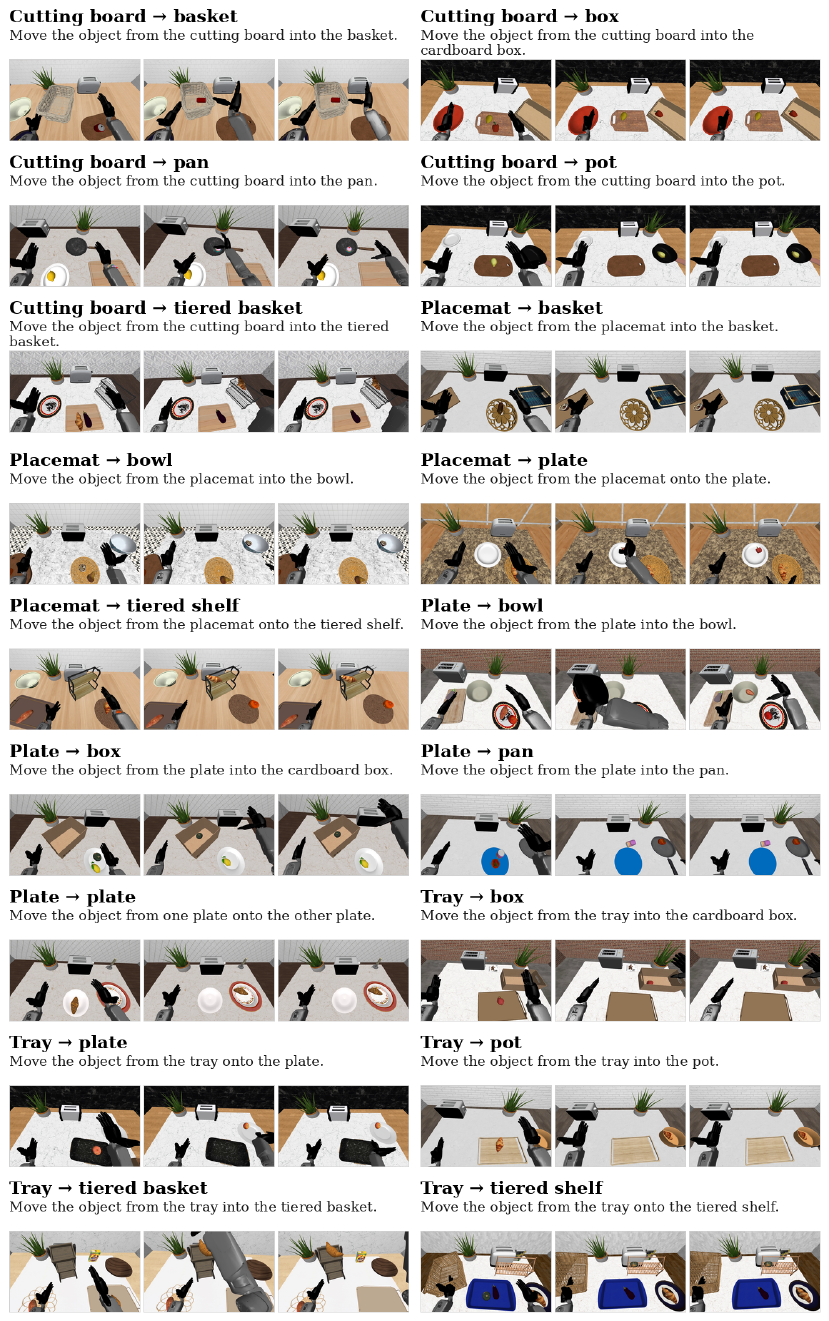}%
  \else
    \includegraphics[width=\linewidth]{fig/paper/gr1-pick-and-place.pdf}%
  \fi
  \caption{\textbf{Pick-and-Place on RoboCasa-GR1.}
  Each triplet shows a successful \mbox{HERON-E0} rollout
  for one of the 18 tasks, in the same chronological order
  as in Figure~\ref{fig:gr1-main-rollouts-a}.}
  \label{fig:gr1-main-rollouts-b}
\end{figure}
\endgroup

\FloatBarrier

\paragraph{HUMANO.}
Starting from the same pretrained \mbox{System~1} checkpoint,
we fine-tune one policy per suite on
\mbox{HUMANO}~\citep{fu2026humano} (\emph{Per-Suite}).
For each of the 100 tasks, we run 25 episodes in the
in-distribution (ID) setting on \mbox{HUMANO} and
25 episodes under each of the seven out-of-distribution
(OOD) conditions on \mbox{HUMANO-Plus}.

\begin{table}[!htb]
  \HeroTable
  \caption{\textbf{Task success rates (\%) on HUMANO and HUMANO-Plus
  under the \emph{Per-Suite} protocol.}
  In (a), \emph{Task} and \emph{Suite} are unweighted means over
  100 tasks and eight suites, respectively. In (b), \emph{Mean}
  weights all tasks and all seven OOD conditions equally.
  Baselines are from the HUMANO leaderboard~\citep{humano2026leaderboard}.
  Bold model names identify our method. In each column, bold numbers
  on blue and underlined numbers on light blue mark the best and
  second-best results, respectively. Ties share the same formatting.}
  \label{tab:heron-humano}

  \setlength{\tabcolsep}{1.6pt}

  \begin{tabular*}{\linewidth}{
    @{\extracolsep{\fill}}lcccccccccc@{}
  }
    \toprule
    \multicolumn{11}{@{}l}{
      \HeroHead{(a) HUMANO, in-distribution (ID)}
    } \tabularnewline
    \midrule

    & \multicolumn{2}{c}{\HeroHead{Mean}}
    & \multicolumn{8}{c}{\HeroHead{Task Suites}}
    \tabularnewline

    \cmidrule(lr){2-3}
    \cmidrule(l){4-11}

    \HeroHead{Method}
    & \HeroHead{Task}
    & \HeroHead{Suite}
    & \HeroHead{Basic}
    & \HeroHead{Advanced}
    & \HeroHead{Spatial}
    & \HeroHead{Object}
    & \HeroHead{Movement}
    & \HeroHead{Goal}
    & \HeroHead{Long}
    & \HeroHead{Conditional}
    \tabularnewline
    \midrule

    CHAMP
    & \HeroNext{33.4} & \HeroNext{35.1}
    & \HeroNext{66.0} & 22.4
    & \HeroBest{35.8} & \HeroBest{50.4}
    & \HeroBest{51.6} & \HeroNext{18.0}
    & \HeroNext{16.8} & \HeroNext{20.0}
    \tabularnewline

    GR00T N1.7
    & 27.8 & 28.5 & 21.6 & 34.0
    & \HeroBest{35.8} & 41.6 & 36.4
    & \HeroBest{19.2} & 14.6 & \HeroBest{24.8}
    \tabularnewline

    $\pi_{0.5}$
    & 22.2 & 23.9 & 20.4 & \HeroBest{37.6}
    & 27.0 & 41.6 & 38.4 & 8.8 & 3.8 & 13.6
    \tabularnewline

    $\lambda_{0}$
    & 16.8 & 18.2 & 22.0 & 7.6 & 18.0
    & 28.8 & 46.0 & 4.8 & 4.4 & 14.0
    \tabularnewline

    $\Psi_{0}$
    & 13.5 & 15.2 & 8.8 & 17.6 & 12.6
    & 31.6 & 38.4 & 4.8 & 1.0 & 6.4
    \tabularnewline

    ACT
    & 10.1 & 11.2 & 4.0 & 2.4 & 9.8
    & 32.0 & 29.6 & 3.6 & 1.2 & 7.2
    \tabularnewline

    Flow Matching
    & 8.7 & 9.2 & 2.0 & 1.2 & 9.8
    & 26.4 & 20.0 & 4.4 & 3.2 & 6.8
    \tabularnewline

    Diffusion Policy
    & 4.2 & 4.6 & 2.8 & 0.4 & 4.6
    & 12.4 & 11.6 & 3.6 & 0.6 & 0.4
    \tabularnewline

    \midrule

    \HeroModel{HERON-E0}
    & \HeroBest{35.0} & \HeroBest{37.2}
    & \HeroBest{72.4} & \HeroNext{36.8}
    & \HeroNext{35.6} & \HeroNext{48.4}
    & \HeroNext{51.2} & 17.6
    & \HeroBest{17.2} & 18.4
    \tabularnewline

    \bottomrule
  \end{tabular*}

  \par\medskip

  \begin{tabular*}{\linewidth}{
    @{\extracolsep{\fill}}lcccccccc@{}
  }
    \toprule

    \multicolumn{9}{@{}l}{
      \HeroHead{(b) HUMANO-Plus, out-of-distribution (OOD)}
    } \tabularnewline
    \midrule

    \HeroHead{Method}
    & \HeroHead{Mean}
    & \HeroHead{Distractor}
    & \HeroHead{Lighting}
    & \HeroHead{Background}
    & \HeroHead{Camera}
    & \HeroHead{Language}
    & \HeroHead{Sensor}
    & \HeroHead{Robot Init.}
    \tabularnewline
    \midrule

    CHAMP
    & \HeroNext{19.4}
    & 20.7 & 23.7 & 27.9 & 10.2
    & \HeroBest{26.0} & 9.8 & 17.1
    \tabularnewline

    GR00T N1.7
    & 19.3
    & \HeroNext{27.8} & \HeroNext{26.3}
    & \HeroNext{31.6} & 1.2 & 23.8 & 2.3
    & \HeroBest{22.2}
    \tabularnewline

    $\pi_{0.5}$
    & 16.2 & 19.1 & 18.4 & 20.4
    & \HeroNext{12.8} & 21.0 & 7.0 & 15.0
    \tabularnewline

    $\lambda_{0}$
    & 11.7 & 15.6 & 9.6 & 13.3
    & \HeroNext{12.8} & 15.0
    & \HeroNext{13.2} & 2.7
    \tabularnewline

    $\Psi_{0}$
    & 8.6 & 9.6 & 10.9 & 11.7
    & 5.8 & 12.0 & 2.2 & 8.3
    \tabularnewline

    ACT
    & 5.3 & 5.6 & 3.1 & 8.8
    & 2.0 & 8.6 & 1.6 & 7.5
    \tabularnewline

    Flow Matching
    & 5.0 & 5.1 & 2.1 & 9.0
    & 0.7 & 10.2 & 0.6 & 7.2
    \tabularnewline

    Diffusion Policy
    & 2.2 & 3.4 & 1.4 & 4.3
    & 0.1 & 3.9 & 0.3 & 2.1
    \tabularnewline

    \midrule

    \HeroModel{HERON-E0}
    & \HeroBest{23.6}
    & \HeroBest{31.4}
    & \HeroBest{26.5}
    & \HeroBest{32.5}
    & \HeroBest{13.9}
    & \HeroNext{25.5}
    & \HeroBest{15.6}
    & \HeroNext{20.2}
    \tabularnewline

    \bottomrule
  \end{tabular*}
  \arrayrulecolor{black}
\end{table}

\FloatBarrier

\textbf{\mbox{HERON-E0}} ranks first among the methods in
Table~\ref{tab:heron-humano}(a) with a mean success rate of
\textcolor{black}{35.0\%} across the 100 tasks,
\textcolor{black}{1.6} percentage points above CHAMP
(\textcolor{black}{33.4\%}).
On \mbox{HUMANO-Plus} (Table~\ref{tab:heron-humano}(b)),
it achieves the highest mean success rate
(\textcolor{black}{23.6\%} vs.\ \textcolor{black}{19.4\%}
for CHAMP), ranking first in five of the seven OOD conditions
and second in the other two.

\subsubsection{Navigation}
\label{sec:navigation-results}

\textcolor{black}{We evaluate \textbf{\mbox{HERON-E0}} on five real-world
indoor navigation tasks.
In each task, the robot must follow a language instruction to
navigate from a specified starting location to a designated
destination. We initialize the navigation policy from the same
pretrained \mbox{System~1} checkpoint used in the manipulation experiments
(Section~ \ref{sec:downstream}) and
fine-tune it on navigation demonstrations to predict waypoints.}

\textcolor{black}{Table~\ref{tab:real-navigation}}
compares \textbf{\mbox{HERON-E0}} with four baselines on the five routes.
We run ten trials per policy on each route. A trial is successful
if the robot reaches the designated destination.

\begin{table}[htbp]
  \HeroTable
  \caption{\textbf{Navigation success rates (\%) on five real-world indoor routes.}
  For each policy and route, we report the percentage of ten trials
  in which the robot reaches the designated destination.
  \emph{Mean} is the unweighted mean across the five routes. The bold model name identifies our method. In each column, bold numbers with blue shading mark the highest success rate, and underlined numbers with lighter blue shading mark
  the second highest. Ties share the same formatting.}
  \label{tab:real-navigation}
  \begin{tabular*}{\linewidth}{@{\extracolsep{\fill}}lcccccc@{}}
    \toprule
            \HeroHead{Method}
    & \HeroHead{Mean}
    & \HeroHead{\shortstack{Living room\\to sofa}}
    & \HeroHead{\shortstack{Sofa\\to balcony}}
    & \HeroHead{\shortstack{Balcony\\to dining table}}
    & \HeroHead{\shortstack{Dining table\\to kitchen}}
    & \HeroHead{\shortstack{Kitchen\\to bookcase}} \\
    \midrule
    GR00T N1.7
    & \HeroNext{88.0} & \HeroBest{100.0} & \HeroNext{80.0} & \HeroNext{70.0} & \HeroBest{90.0} & \HeroBest{100.0} \\
    HEX
    & 78.0 & \HeroNext{80.0} & \HeroNext{80.0} & 60.0 & \HeroNext{70.0} & \HeroBest{100.0} \\
    $\pi_{0.5}$
    & 54.0 & 50.0 & 60.0 & 40.0 & 60.0 & 60.0 \\
    $\Psi_0$
    & 80.0 & \HeroNext{80.0} & 60.0 & \HeroBest{80.0} & \HeroBest{90.0} & \HeroNext{90.0} \\
    \midrule
    \HeroModel{\mbox{HERON-E0}}
    & \HeroBest{94.0} & \HeroBest{100.0} & \HeroBest{100.0}
    & \HeroBest{80.0} & \HeroBest{90.0} & \HeroBest{100.0} \\
    \bottomrule
  \end{tabular*}
  \arrayrulecolor{black}
\end{table}

\textcolor{black}{\textbf{\mbox{HERON-E0}} achieves the highest mean
success rate across the five routes (94.0\%), exceeding the
best-performing baseline, GR00T N1.7 (88.0\%), by 6.0 percentage
points. Compared with GR00T N1.7, \textbf{\mbox{HERON-E0}} achieves
higher success rates when navigating from the sofa to the balcony
(100.0\% vs.\ 80.0\%) and from the balcony to the dining table
(80.0\% vs.\ 70.0\%). The two policies achieve the same success rate
on each of the other three routes.}

\FloatBarrier

\subsubsection{Whole-Body Motion Generation}
\label{sec:whole-body-generation}

\textcolor{black}{We evaluate how closely the fine-tuned
\textbf{\mbox{HERON-E0}} \mbox{System~1} policy reproduces held-out reference
motions given either a text description or sparse kinematic targets.
\mbox{System~1} predicts future motion latents directly. For baselines that generate body poses, we retarget the
generated motion to the canonical humanoid skeleton when
necessary and
\textcolor{black}{apply the same fixed trajectory-to-latent mapping
used for the reference trajectories}
(Section~\ref{sec:canonical-skeleton})}.

\textcolor{black}{We report the mean squared error (MSE) between the
predicted and reference motion latents in the shared whole-body
motion representation. We also report mean per-joint position error
(MPJPE), measured in millimeters on the canonical humanoid skeleton.
Because a text description or a set of sparse targets can admit
multiple motions, both metrics quantify agreement with the reference
trajectory for each test example.}

\paragraph{Generation from text.}
Each method receives a description of the reference motion.
For \mbox{System~1}, the temporal offset identifies the prediction
window within the described trajectory
(Section~\ref{sec:masked-input}).
To compute MPJPE, we decode the motion latents
for all methods with the same motion decoder and compare the
resulting joint positions with the reference positions.

\begin{table}[htbp]
  \HeroTable
  \caption{\textbf{Text-conditioned whole-body motion generation.}
  Latent MSE is the mean squared error between predicted and
  reference motion latents.
  We compute mean per-joint position error (MPJPE, mm)
  after decoding all predictions with the same motion decoder.
  The bold model name identifies our method.
  Lower is better for both metrics ($\downarrow$).
  In each column, bold numbers with blue shading mark the lowest
  error, and underlined numbers with lighter blue shading mark
  the second lowest.
  Of the two methods displayed at 77.8\,mm, TEXEDO has the
  lower MPJPE before rounding.}
  \label{tab:text-to-motion}

  \renewcommand{\HeroMarkWidth}{4.4em}
  \begin{tabular*}{\linewidth}{
    @{\extracolsep{\fill}}lcc@{}
  }
    \toprule

    \HeroHead{Method}
    & \HeroWide{0.245}{Latent MSE ($\times 10^{-3}$) $\downarrow$}
    & \HeroWide{0.245}{MPJPE (mm) $\downarrow$} \\
    \midrule

    ARDY~\citep{zhao2026ardy}
    & 63.5 & 117.9 \\

    Kimodo~\citep{rempe2026kimodo}
    & 84.3 & 143.8 \\

    Motius HYMotion-G1~\citep{wen2025hymotion,lingmotiusg1}
    & 54.9 & 77.8 \\

    TEXEDO~\citep{cao2026texedo}
    & \HeroNext{54.5} & \HeroNext{77.8} \\

    \midrule

    \HeroModel{\mbox{HERON-E0}}
    & \HeroBest{16.4} & \HeroBest{38.9} \\

    \bottomrule
  \end{tabular*}
  \arrayrulecolor{black}
\end{table}

With text conditioning, \textbf{\mbox{HERON-E0}} achieves
the lowest latent MSE
(\textcolor{black}{$16.4\times 10^{-3}$})
and MPJPE (\textcolor{black}{38.9}\,mm) among the
five methods (Table~\ref{tab:text-to-motion}).
TEXEDO ranks second on both metrics, with a latent MSE of
\textcolor{black}{$54.5\times 10^{-3}$} and an MPJPE of
\textcolor{black}{77.8}\,mm.
The difference in MPJPE is \textcolor{black}{38.9}\,mm.

\paragraph[Generation from sparse kinematic targets.]{%
  Generation from sparse kinematic targets.}

For each held-out reference trajectory, all methods
use the same prediction windows and sparse kinematic targets for
the root and end effectors. Each baseline receives the targets
in the format it supports. \mbox{System~1} receives the body
state and motion points defined in
Section~\ref{sec:canonical-skeleton}.
We obtain the motion points by applying forward kinematics to the
canonical trajectory and expressing the positions of the designated
body points in the pelvis frame.

\begin{table}[htbp]
  \HeroTable
  \caption{\textbf{Whole-body motion generation from sparse
  kinematic targets.}
  All methods share the same reference trajectories, prediction
  windows, and targets for the root and end effectors.
  Latent MSE is the mean squared error between predicted and
  reference motion latents.
  MPJPE measures mean per-joint position error (mm) on the
  canonical humanoid skeleton.
  The bold model name identifies our method.
  Lower is better for both metrics ($\downarrow$).
  In each column, bold numbers with blue shading mark the lowest
  error, and underlined numbers with lighter blue shading mark
  the second lowest.}
  \label{tab:goal-locomotion}

  \renewcommand{\HeroMarkWidth}{4.4em}
  \begin{tabular*}{\linewidth}{
    @{\extracolsep{\fill}}lcc@{}
  }
    \toprule

    \HeroHead{Method}
    & \HeroWide{0.245}{Latent MSE ($\times 10^{-3}$) $\downarrow$}
    & \HeroWide{0.245}{MPJPE (mm) $\downarrow$} \\
    \midrule

    ARDY~\citep{zhao2026ardy}
    & 101.9 & 250.5 \\

    Kimodo~\citep{rempe2026kimodo}
    & 106.4 & 231.9 \\

    MaskedMimic\textcolor{black}{~\citep{tessler2024maskedmimic}}
    & \HeroNext{58.1} & \HeroNext{123.1} \\

    \midrule

    \HeroModel{\mbox{HERON-E0}}
    & \HeroBest{56.5} & \HeroBest{119.8} \\

    \bottomrule
  \end{tabular*}
  \arrayrulecolor{black}
\end{table}

With sparse kinematic targets, \textbf{\mbox{HERON-E0}}
achieves the lowest error on both metrics
(Table~\ref{tab:goal-locomotion}).
Compared with MaskedMimic, the strongest baseline,
\textbf{\mbox{HERON-E0}} reduces latent MSE from
\textcolor{black}{$58.1\times 10^{-3}$} to
\textcolor{black}{$56.5\times 10^{-3}$}
and MPJPE from \textcolor{black}{123.1}\,mm to
\textcolor{black}{119.8}\,mm,
a decrease of \textcolor{black}{3.3}\,mm.

\begin{figure}[htbp]
  \centering
  \ifheronPDF
    \includegraphics{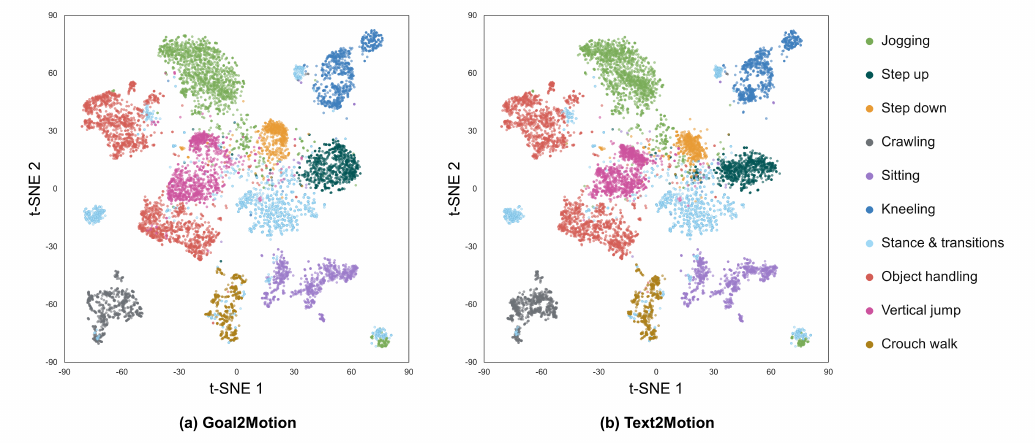}%
  \else
    \includegraphics[width=\linewidth]{fig/paper/HERON-E0_SONIC_tSNE_Motion_10_Paired.pdf}%
  \fi
  \caption[Visualization of whole-body motion representations.]{%
  \textbf{t-SNE visualization of whole-body motion representations.}
  \textbf{(a)} Generation from sparse kinematic targets
  \textcolor{black}{(Goal2Motion)}.
  \textbf{(b)} Generation from text
  \textcolor{black}{(Text2Motion)}.
  Each point represents a motion clip, and its color indicates
  the motion category.}
  \label{fig:action-feature-projection}
\end{figure}

\paragraph{Visualization of whole-body motion representations.}
Latent MSE and MPJPE quantify how closely each generated motion
matches its \textcolor{black}{ground-truth trajectory}. To examine
clustering by motion category, we compare \textcolor{black}{the motion
representations predicted by} \textbf{\mbox{HERON-E0}} under
both conditioning settings.
For each motion clip, we average the frame-level SONIC latents
to obtain a clip-level representation. We use $t$-distributed
stochastic neighbor embedding (t-SNE)~\citep{maaten2008tsne} to
\textcolor{black}{project these representations into two dimensions.}
\textcolor{black}{As shown in Figure~\ref{fig:action-feature-projection},
similar clustering patterns emerge under both conditioning settings.
In particular, clips labeled \emph{Step up} and \emph{Step down}
occupy largely distinct regions, as do those labeled \emph{Sitting}
and \emph{Kneeling}.}

\FloatBarrier

\subsubsection{Real-World Loco-Manipulation}
\label{sec:scope-checks}
\label{sec:supp-real}
\label{sec:supp-real-data}
\label{sec:supp-real-protocol}
\label{sec:supp-real-results}
\label{sec:deployment}
\label{sec:supp-real-deploy}
\label{sec:action-chunking}
\label{sec:closed-loop}
\label{sec:inference-efficiency}

\paragraph{Deployment on the \mbox{Noetix~N3}.}
The N3 has 29 degrees of freedom (DoF) in its body and two
single-DoF grippers developed by Noetix. A head-mounted
RealSense D435i depth camera captures $848\times480$
egocentric RGB images at 30\,Hz.

We fine-tune the shared pretrained policy on N3 demonstrations.
At each replanning step, \mbox{System~1} receives a natural-language
task instruction, one RGB image, and a 31-dimensional
proprioceptive state (29 joint angles and two gripper positions).

\mbox{System~1} predicts 32-step action chunks. At an action sampling
rate of 30\,Hz, each chunk spans approximately 1.07\,s.
The minimum action chunk stride is 8~steps (267\,ms), yielding
a nominal overlap of 24~steps (800\,ms). The \mbox{System~0}
motion tracking policy runs at 50\,Hz, and the N3 updates body
joint targets at 1{,}000\,Hz (Table~\ref{tab:deployment_settings}).

\begin{table}[t]
  \HeroTable
  \renewcommand{\arraystretch}{1.02}
  \captionsetup{skip=4pt}
  \caption{\textbf{Action prediction and control settings for real-world deployment.}
  Both robots use an action prediction horizon of 32~steps.
  The \mbox{Noetix~N3} uses a minimum action chunk stride of 8~steps,
  corresponding to a nominal overlap of 24~steps, whereas the
  \mbox{Unitree~G1} uses a fixed action chunk stride of 26~steps,
  resulting in an overlap of 6~steps.}
  \label{tab:deployment_settings}
  \begin{tabular*}{\linewidth}{@{\extracolsep{\fill}}lcc@{}}
    \toprule
    \HeroHead{Parameter}
    & \HeroWide{0.22}{\mbox{Noetix~N3}}
    & \HeroWide{0.22}{\mbox{Unitree~G1}} \\
    \midrule
    Action prediction horizon (steps)          & 32      & 32  \\
    Action chunk stride (steps)                & 8       & 26  \\
    Action chunk overlap (steps)               & 24      & 6   \\
    \addlinespace[0.25em]
    Action sampling rate (Hz)                  & 30      & 50  \\
    Motion tracking policy inference rate (Hz) & 50      & 50  \\
    Body joint target update rate (Hz)                & 1{,}000 & 500 \\
    \bottomrule
  \end{tabular*}
  \arrayrulecolor{black}
\end{table}

\paragraph{Tasks and results on the N3.}
We run ten trials per policy per task.
In \emph{Wipe the table}, the robot must use a cloth to remove
water stains from a tabletop. In \emph{Discard a paper cup},
the robot must walk to a trash bin and toss a paper cup into it.
In \emph{Pass the water}, the robot must pick up a bottle of water
in the kitchen, carry it to the living room, and hand it to a person.

\begin{samepage}
As shown in Table~\ref{tab:real-n3}, \textbf{\mbox{HERON-E0}}
achieves the highest mean success rate (70.0\%, 21 of 30 trials),
10.0 percentage points above $\Psi_0$ (60.0\%, 18 of 30 trials).
It ranks first on \emph{Wipe the table} (100.0\% vs.\ 90.0\% for $\Psi_0$)
and \emph{Discard a paper cup} (80.0\% vs.\ 50.0\% for each baseline).
On \emph{Pass the water}, $\Psi_0$ achieves the highest success
rate (40.0\%), followed by \textbf{\mbox{HERON-E0}} and HEX
(30.0\% each).
\par
\end{samepage}

\begingroup
\setlength{\intextsep}{6pt}
\begin{table}[H]
  \HeroTable
  \renewcommand{\arraystretch}{1.02}
  \captionsetup{skip=4pt}
  \caption{\textbf{Real-world task success rates (\%) on the
  \mbox{Noetix~N3} humanoid.}
  We run ten trials per policy per task.
  \emph{Mean} is the unweighted mean across the three tasks.
  The bold model name identifies our method.
  In each column, bold numbers with blue shading mark the
  highest success rate, and underlined numbers with lighter
  blue shading mark the second highest. Ties share the same
  formatting.}
  \label{tab:real-n3}
  \begin{tabular*}{\linewidth}{@{\extracolsep{\fill}}lcccc@{}}
    \toprule
    \HeroHead{Method}
    & \HeroHead{Mean}
    & \HeroWide{0.23}{Wipe the table}
    & \HeroWide{0.23}{Discard a paper cup}
    & \HeroWide{0.23}{Pass the water} \\
    \midrule

    GR00T N1.7~\citep{nvidia2026grootn17}
    & 43.3
    & 70.0
    & \HeroNext{50.0}
    & 10.0 \\

    HEX~\citep{bai2026hex}
    & 46.7
    & 60.0
    & \HeroNext{50.0}
    & \HeroNext{30.0} \\

    $\Psi_0$~\citep{wei2026psi0}
    & \HeroNext{60.0}
    & \HeroNext{90.0}
    & \HeroNext{50.0}
    & \HeroBest{40.0} \\

    \midrule
    \HeroModel{\mbox{HERON-E0}}
    & \HeroBest{70.0}
    & \HeroBest{100.0}
    & \HeroBest{80.0}
    & \HeroNext{30.0} \\

    \bottomrule
  \end{tabular*}
  \arrayrulecolor{black}
\end{table}

\begin{figure}[H]
  \centering
  \captionsetup{skip=4pt}
  \ifheronPDF
    \includegraphics{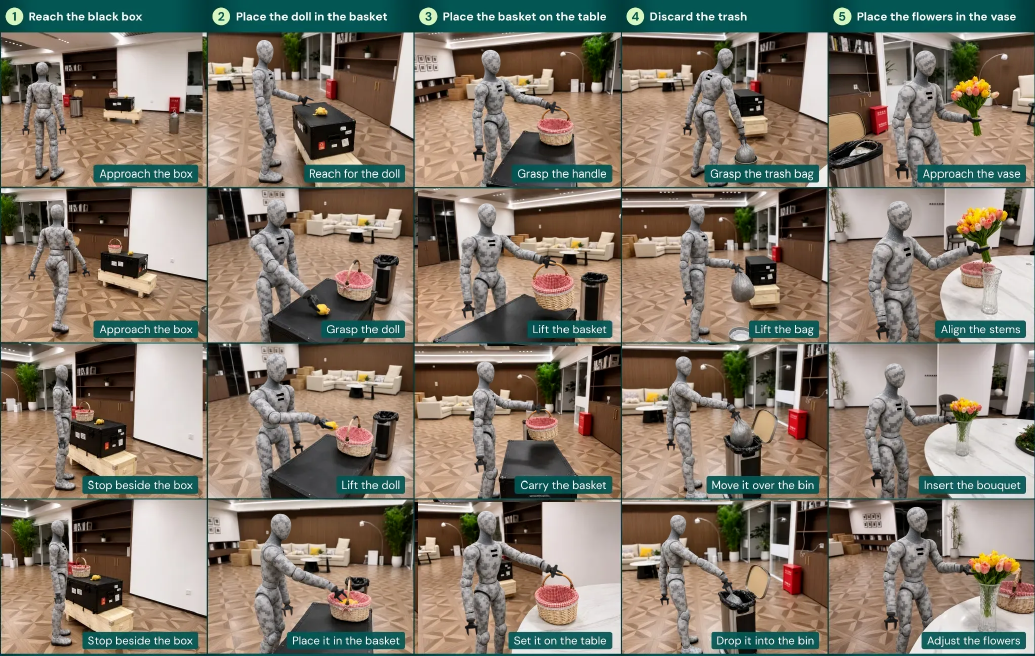}%
  \else
    \includegraphics[width=\linewidth]{fig/paper/N3_Five_Tasks_Seamless.pdf}%
  \fi
  \caption[Real-world loco-manipulation tasks.]{%
  \textcolor{black}{\textbf{Illustrations of the five loco-manipulation tasks evaluated on the \mbox{Noetix~N3}.}
  Each column shows successive stages of a task from top to
  bottom, following the task order in
  Table~ \ref{tab:real-vla}}.}
  \label{fig:real-task-stages}
\end{figure}
\endgroup

\paragraph{Deployment on the \mbox{Unitree~G1}.}
\textcolor{black}{All methods in}
Table~\ref{tab:real-vla}
\textcolor{black}{are evaluated on the same hardware platform.}
The robot is equipped with two Dex3 hands, each with
seven degrees of freedom.

For each of the five tasks, we initialize a separate
\mbox{System~1} policy for \textbf{\mbox{HERON-E0}} from the same
pretrained checkpoint used for the N3. We fine-tune each
policy on demonstrations collected on the G1 for the
corresponding task. All five policies share the same
\mbox{System~0} motion decoder and hand controllers.

At each replanning step, \mbox{System~1} receives a task
instruction, a single $256\times256$ RGB image, and a
43-dimensional proprioceptive state. Depending on the task,
the image comes from a chest-mounted RealSense D405 or a
head-mounted RealSense D435i.
Section~\ref{sec:spatial-goals} separately evaluates the effect
of providing a spatial goal derived from the 3D interaction
point predicted by \textbf{\mbox{E0-Ground}}
(Section~\ref{sec:grounded-interface}).

The flow-matching action expert in \mbox{System~1} predicts
32-step action chunks. Each action consists of a 64-dimensional
whole-body motion latent and a 14-dimensional vector of hand
commands, seven per hand. At an action sampling rate of 50\,Hz,
each chunk spans 640\,ms. The G1 uses a fixed action chunk stride
of 26~steps (520\,ms). After the G1 executes the first 26 actions,
\mbox{System~1} replans from the latest observation.
The remaining six actions form the prefix of the next chunk,
yielding a 120\,ms overlap (Table~\ref{tab:deployment_settings}).

The \mbox{System~0} motion tracking policy runs at 50\,Hz.
Its fixed onboard motion decoder maps the denormalized motion
latent and the ten most recent proprioceptive observations to
offsets from the default joint positions. For body joint $i$, the
corresponding position target is
\begin{equation}
  q_i^{\mathrm{target}}
  = q_i^{\mathrm{default}} + s_i\,a^{\mathrm{dec}}_{k(i)},
  \label{eq:joint-position-target}
\end{equation}
where $q_i^{\mathrm{default}}$ is the joint position in the default
stance, $k(i)$ indexes the decoder output for joint $i$, and $s_i$
scales that output. The motor control loop updates body joint
position targets at 500\,Hz with fixed proportional and derivative gains.
We reorder the hand commands to match the Dex3 actuator layout
and send them directly to the hand actuators.

\paragraph{Tasks and evaluation protocol.}
We evaluate five real-world loco-manipulation tasks
\textcolor{black}{illustrated in
Figure~\ref{fig:real-task-stages}}.
The first task requires the robot to reach a black box while
avoiding obstacles. In the second, the robot must pick up a
doll and place it in a basket. In the third, it must lift
a basket, carry it to a table, and set it down.
In the fourth, it must pick up litter from the floor and
place it in a bin. In the final task, it must grasp a flower
stem and insert it into a vase so that it remains in place.

For each task, we fine-tune \textbf{\mbox{HERON-E0}} and the
baseline without motion pretraining for two epochs on the
same \textcolor{black}{set of demonstrations}. We also evaluate
\textbf{\mbox{HERON-E0}} fine-tuned on half of these demonstrations.
We evaluate the four external methods after three epochs
of fine-tuning. For each policy and task, we run ten trials
and report the percentage of trials that satisfy the task's
success criterion (Table~%
\ref{tab:real-vla}).

\begin{table}[H]
  \HeroTable
  \caption{\textbf{Real-world task success rates (\%) on the \mbox{Unitree~G1}.}
  We run ten trials per policy per task.
  Reaching the black box requires obstacle avoidance.
  The labels 50\% and 100\% indicate the fraction of available
  fine-tuning demonstrations used per task.
  \emph{Mean} is the unweighted mean across the five tasks.
  Bold model names identify our policies.
  In each column, bold numbers with blue shading mark the highest
  success rate, and underlined numbers with lighter blue shading mark
  the second highest. Ties share the same formatting.}
  \label{tab:real-vla}
  \setlength{\tabcolsep}{2.2pt}
  \begin{tabular*}{\linewidth}{@{\extracolsep{\fill}}lcccccc@{}}
    \toprule
        \HeroHead{Method}
    & \HeroHead{Mean}
    & \HeroHead{\shortstack{Reach the\\black box}}
    & \HeroHead{\shortstack{Place the doll\\in the basket}}
    & \HeroHead{\shortstack{Place the basket\\on the table}}
    & \HeroHead{\shortstack{Discard the\\trash}}
    & \HeroHead{\shortstack{Place the flowers\\in the vase}} \\
    \midrule
    GR00T N1.7~\citep{nvidia2026grootn17}
    & \HeroNext{76.0}
    & \HeroNext{90.0}
    & \HeroNext{70.0}
    & \HeroNext{80.0}
    & \HeroNext{70.0}
    & \HeroNext{70.0} \\
    GR00T N1.7 (50\%)
    & 56.0 & 80.0 & 50.0 & 70.0 & 30.0 & 50.0 \\
    $\pi_{0.5}$~\citep{black2025pi05}
    & 62.0 & 70.0 & 60.0 & \HeroNext{80.0} & 40.0 & 60.0 \\
    $\Psi_0$~\citep{wei2026psi0}
    & 70.0 & 80.0 & \HeroNext{70.0}
    & \HeroNext{80.0} & 50.0 & \HeroNext{70.0} \\
    HEX~\citep{bai2026hex}
    & 62.0 & 80.0 & \HeroNext{70.0} & 70.0 & 50.0 & 40.0 \\
    \midrule
    Baseline w/o motion pretraining
    & 72.0 & 80.0 & \HeroNext{70.0}
    & 70.0 & 60.0 & \HeroBest{80.0} \\
    \HeroModel{\mbox{HERON-E0}} (50\%)
    & 72.0 & \HeroNext{90.0} & \HeroNext{70.0}
    & \HeroNext{80.0} & 60.0 & 60.0 \\
    \HeroModel{\mbox{HERON-E0}} (100\%)
    & \HeroBest{90.0} & \HeroBest{100.0} & \HeroBest{80.0}
    & \HeroBest{100.0} & \HeroBest{90.0} & \HeroBest{80.0} \\
    \bottomrule
  \end{tabular*}
  \arrayrulecolor{black}
\end{table}

\begin{samepage}
\paragraph{Results on the G1.}
With all available demonstrations, \textbf{\mbox{HERON-E0}}
achieves the highest mean success rate across the five tasks
(90.0\%, Table~\ref{tab:real-vla}), exceeding the baseline
without motion pretraining (72.0\%) by 18.0 percentage points.
With half as many demonstrations per task,
\textbf{\mbox{HERON-E0}} matches the 72.0\% mean success rate
of the baseline trained on the full set.
\par
\end{samepage}

\FloatBarrier

\subsection{Grounded Interaction Goals}
\label{sec:component-evaluation}

\textcolor{black}{We first test whether providing a spatial goal
improves task execution when the subtask instruction is fixed.
We then evaluate \textbf{\mbox{E0-Ground}} on 3D interaction point
localization using \textbf{\mbox{AFFORA-Bench}} and assess
\textbf{\mbox{E0-Select}} on MomaGraph-Bench, with particular attention
to sequence planning and object selection.}

\subsubsection{Spatially Guided Execution}
\label{sec:spatial-goals}
\label{sec:integrated-evaluation}
The doll-pickup task tests the effect of an explicit spatial goal.
The robot approaches a doll on a table, grasps it, and holds it
stably. Both conditions use the same policy \textcolor{black}{in the same
scene with the same subtask instruction. In the spatially guided condition, \mbox{System~1} additionally
receives a spatial goal derived from the doll's 3D interaction point for grasping\textcolor{black}{, as predicted by \textbf{\mbox{E0-Ground}}}.}

\textcolor{black}{With this goal, the robot completes the pickup in}
8 of 10 \textcolor{black}{trials, compared with} 5 of 10 trials
\textcolor{black}{without it. The observed success rate therefore
increases} from 50.0\% to 80.0\%.

\textcolor{black}{We next compare the vision--language--action (VLA)
and vision--language--goal--action (VLGA) settings of
\textbf{\mbox{HERON-E0}} on three real-world manipulation tasks.
We run ten trials per task in each setting.
The doll-grasping trials in this comparison are separate
from the doll-pickup trials reported above.}

\textcolor{black}{In the VLA setting, \mbox{System~1} receives a subtask
instruction, current visual observations, and the robot state.
In the VLGA setting, \mbox{System~1} also receives a spatial goal
derived from the 3D interaction point predicted by
\textbf{\mbox{E0-Ground}}
(Section~ \ref{sec:grounded-interface}}).

\begin{table}[H]
  \HeroTable
  \caption{\textbf{Real-world manipulation success rates (\%) with and without a spatial goal.}
  We run ten trials per task in each setting.
  VLA uses the subtask instruction, visual observations, and robot state.
  VLGA adds a spatial goal derived from the 3D interaction point
  predicted by \mbox{E0-Ground}.
  \emph{Mean} is the unweighted mean across tasks.
  Bold values on blue mark column maxima, including ties.}
  \label{tab:vla-vlga}
  \begin{tabular*}{\linewidth}{@{\extracolsep{\fill}}lccccc@{}}
    \toprule
    \HeroHead{Setting} & \HeroHead{Spatial goal} & \HeroHead{Mean} & \HeroHead{Grasp the doll} & \HeroHead{Grasp the basket} & \HeroHead{Place the flowers} \\
    \midrule
    VLA & No
    & 86.7 & 80.0 & \HeroBest{100.0} & 80.0 \\
    VLGA & Yes
    & \HeroBest{100.0} & \HeroBest{100.0} & \HeroBest{100.0}
    & \HeroBest{100.0} \\
    \bottomrule
  \end{tabular*}
  \arrayrulecolor{black}
\end{table}

\textcolor{black}{Across the three tasks, the mean success rate
is 86.7\% in the VLA setting and 100.0\% in the VLGA setting,
a difference of 13.3 percentage points
(Table~ \ref{tab:vla-vlga}}).
For both doll grasping and flower arrangement, the observed
success rate increases from 80.0\% to 100.0\% with the spatial goal.
For basket grasping, both settings achieve 100.0\% success.

\textcolor{black}{In a separate evaluation on four real-world
tasks, an independently trained robot policy receives spatial
goals derived from the 3D interaction points predicted by the
frozen \textbf{\mbox{E0-Ground (4B)}} model. The policy succeeds
in 67 of 80 trials (83.8\%).}

\subsubsection{3D Interaction Grounding}
\label{sec:spatial-evaluation}

We evaluate \textbf{\mbox{E0-Ground (4B)}} and 17 baselines on
all 4{,}000 examples in \textbf{\mbox{AFFORA-Bench}}
(Section~\ref{sec:spatial-data}).
The grounding query specifies the operation and its target object
or part. Given this query and one or more ordered RGB views,
each model predicts a 3D interaction point in the camera frame
of the first view. We measure localization error against the
annotated point in that frame.

To assess the effect of fine-tuning on \textbf{\mbox{AFFORA-4M}},
we include the original Qwen3-VL-4B-Instruct backbone as a baseline.
We fine-tune \textbf{\mbox{E0-Ground (4B)}} on both single-view
and multi-view examples.

Following Eq.~\eqref{eq:localization-accuracy},
we report Acc@5, Acc@10, and Acc@50 at distance thresholds
of 5, 10, and 50\,cm, respectively.
Invalid predictions count as misses at all three thresholds.
For valid predictions, we report the mean (MDE), median (MedDE),
90th percentile (P90), and root mean square (RMSE) of the 3D
Euclidean distances. \textcolor{black}{The depth and lateral metrics
resolve this error along two spatial components.} Depth MAE
measures the mean absolute error along the optical axis,
\textcolor{black}{while lateral error gives} the mean Euclidean
distance in the reference camera's \(xy\)-plane.

\begin{table}[!t]
  \HeroTable
  \caption{\textbf{3D interaction grounding on \mbox{AFFORA-Bench}.}
  We compute gains from unrounded accuracies and round all results to two
  decimal places using the round-half-up rule. The bold model name identifies
  our method. In each column, bold values on blue mark the best result and
  underlined values on light blue mark the second best. Ties at the reported
  precision share the same formatting.}
  \label{tab:spatial-main}
  \setlength{\tabcolsep}{0.5pt}
  \newcommand{\hzerogroup}[1]{%
    \multicolumn{10}{@{}l@{}}{\HeroHead{#1}}}
  \begin{tabular*}{\linewidth}{@{\extracolsep{\fill}}lccccccccc@{}}
    \toprule
    \HeroHead{Model}
    & \multicolumn{3}{c}{\HeroHead{Accuracy (\%)~$\uparrow$}}
    & \multicolumn{6}{c}{\HeroHead{Error (m)~$\downarrow$}} \\
    \cmidrule(lr){2-4}\cmidrule(lr){5-10}
    & \HeroHead{Acc@5}
    & \HeroHead{Acc@10}
    & \HeroHead{Acc@50}
    & \HeroHead{MDE}
    & \HeroHead{MedDE}
    & \HeroHead{P90}
    & \HeroHead{RMSE}
    & \HeroHead{\shortstack{Depth\\MAE}}
    & \HeroHead{\shortstack{Lateral\\error}} \\
    \midrule

    \hzerogroup{Proprietary Models} \\
    GPT-6 Astra~\citep{gpt6astra}
    & 2.75 & 10.95 & 78.95
    & 0.36 & 0.29 & 0.70
    & \HeroNext{0.45} & 0.25 & \HeroNext{0.21} \\
    Gemini-4-Argon~\citep{gemini4}
    & \HeroNext{3.40} & \HeroNext{13.73} & \HeroNext{83.38}
    & \HeroNext{0.34} & \HeroNext{0.25} & \HeroNext{0.64}
    & 0.48 & \HeroNext{0.23} & \HeroNext{0.21} \\
    Doubao Seed 2.1 Pro~\citep{seed21}
    & 0.55 & 2.13 & 62.33 & 0.49 & 0.43 & 0.82 & 0.58 & 0.35 & 0.29 \\
    \midrule

    \hzerogroup{Open-source General Models} \\
    DeepSeek-V4.1-Flash~\citep{deepseekv41}
    & 0.10 & 1.08 & 26.08 & 0.86 & 0.74 & 1.56 & 1.02 & 0.46 & 0.66 \\
    Qwen3-VL-2B-Instruct~\citep{qwen3vl2025}
    & 0.03 & 0.80 & 36.83 & 0.73 & 0.58 & 1.31 & 1.23 & 0.40 & 0.53 \\
    Qwen3-VL-4B-Instruct
    & 0.25 & 1.08 & 31.10 & 0.74 & 0.65 & 1.34 & 0.87 & 0.46 & 0.50 \\
    Qwen3-VL-8B-Instruct
    & 0.13 & 0.80 & 32.88 & 0.68 & 0.61 & 1.15 & 0.77 & 0.49 & 0.38 \\
    Qwen3.5-9B~\citep{qwen35}
    & 0.08 & 0.58 & 22.30 & 0.78 & 0.72 & 1.28 & 0.89 & 0.62 & 0.40 \\
    Qwen3.5-27B
    & 0.55 & 1.43 & 31.73 & 0.68 & 0.62 & 1.16 & 0.79 & 0.57 & 0.31 \\
    InternVL3.5-38B~\citep{internvl35}
    & 0.00 & 0.00 & 6.08 & 1.35 & 1.10 & 2.22 & 2.67 & 0.86 & 0.94 \\
    LLaVA-OneVision-72B~\citep{llava_onevision}
    & 0.00 & 0.00 & 5.30 & 1.44 & 1.19 & 2.61 & 1.67 & 0.84 & 1.04 \\
    \midrule

    \hzerogroup{Spatial VLMs} \\
    SenseNova-SI-1.3-8B~\citep{sensenova_si13}
    & 0.03 & 0.53 & 27.23 & 0.74 & 0.67 & 1.24 & 0.85 & 0.62 & 0.34 \\
    SpatioLM~\citep{spatiolm}
    & 0.00 & 0.00 & 1.03 & 4.10 & 2.11 & 10.48 & 6.06 & 1.09 & 3.72 \\
    SpatialAxiom-9B~\citep{spatialaxiom}
    & 0.55 & 3.95 & 57.33 & 0.50 & 0.41 & 0.96 & 0.63 & 0.31 & 0.35 \\
    \midrule

    \hzerogroup{Embodied VLMs} \\
    RoboBrain2.5-8B-NV~\citep{robobrain25}
    & 0.35 & 1.70 & 46.45 & 0.66 & 0.50 & 1.25 & 0.91 & 0.31 & 0.52 \\
    RynnBrain1.1-9B~\citep{rynnbrain11}
    & 0.03 & 0.05 & 6.93 & 0.94 & 0.89 & 1.38 & 1.01 & 0.87 & 0.28 \\
    Molmo2-ER~\citep{molmo2er}
    & 0.00 & 0.03 & 4.43 & 1.20 & 1.03 & 1.97 & 1.35 & 0.79 & 0.81 \\
    \midrule
    
    \HeroModel{\mbox{E0-Ground (4B)}}
      & \HeroBest{11.75}
      & \HeroBest{34.05}
      & \HeroBest{97.43}
      & \HeroBest{0.18}
      & \HeroBest{0.15}
      & \HeroBest{0.34}
      & \HeroBest{0.23}
      & \HeroBest{0.12}
      & \HeroBest{0.11} \\
    \bottomrule
  \end{tabular*}
  \arrayrulecolor{black}
\end{table}

Among the models in Table~\ref{tab:spatial-main},
\textbf{\mbox{E0-Ground (4B)}} achieves the highest accuracy at
all three distance thresholds and the lowest values for all six
error metrics. Fine-tuning on \textbf{\mbox{AFFORA-4M}} raises
Acc@10 from 1.08\% to 34.05\%, a gain of 32.98 percentage points
over Qwen3-VL-4B-Instruct.
This result is 20.33 percentage points above the strongest
baseline on Acc@10, Gemini-4-Argon (13.73\%).
The mean distance error is 0.18\,m for \textbf{\mbox{E0-Ground (4B)}}
and 0.34\,m for Gemini-4-Argon.

Localization accuracy remains sensitive to the distance threshold.
Although 97.43\% of the predictions fall within 50\,cm of the
annotated site, only 11.75\% fall within 5\,cm. This gap matters
for operations that require contact with a specific object part,
such as pressing a switch.

\FloatBarrier

\subsubsection{Interaction Selection}
\label{sec:progress-evaluation}

At each stage of a multi-step task, \textbf{\mbox{E0-Select}} selects the
next subtask and its target object or part
(Section~\ref{sec:interaction-selection}). We evaluate the 8B selector
on MomaGraph-Bench~\citep{ju2025momagraph}, a public benchmark of
four-option questions.

The six question types in Table~\ref{tab:progress-main} assess
different judgments involved in interaction selection.
Together, these six categories account for
1{,}311 of the 1{,}315 questions in MomaGraph-Bench.
Overall accuracy is computed over all
1{,}315 questions.
The first two correspond directly to the selector's role. Sequence Planning tests
whether the model can order actions according to their dependencies,
and Object Selection tests whether it can identify the target object
for a given operation. Action Reasoning concerns which action is
appropriate in the current scene, while Affordance Reasoning concerns
which interactions a given object supports. Finally, Effect Prediction
asks how an action would change the scene, and Spatial Reasoning
covers spatial relations, distance, and reachability.

Under the \emph{Graph-then-Plan} protocol~\citep{ju2025momagraph},
each model first generates
a task-oriented scene graph from the benchmark inputs and then uses
that graph to select one of the four answers.

\begin{table}[t]
  \HeroTable
  \caption{\textbf{Interaction selection on MomaGraph-Bench.}
  All scores are multiple-choice accuracy (\%) from our Graph-then-Plan evaluation. The bold model name identifies our method. In each column, bold numbers with blue shading mark the highest accuracy, and underlined numbers with lighter blue shading mark the second highest. Ties share the same formatting.}
  \label{tab:progress-main}
  \setlength{\tabcolsep}{2.2pt}
  \begin{tabular*}{\linewidth}{@{\extracolsep{\fill}}lccccccc@{}}
    \toprule
        \HeroHead{Model}
    & \HeroHead{Overall}
    & \HeroHead{\shortstack{Sequence\\Planning}}
    & \HeroHead{\shortstack{Object\\Selection}}
    & \HeroHead{\shortstack{Action\\Reasoning}}
    & \HeroHead{\shortstack{Affordance\\Reasoning}}
    & \HeroHead{\shortstack{Effect\\Prediction}}
    & \HeroHead{\shortstack{Spatial\\Reasoning}} \\
    \midrule
    MomaGraph-R1-7B~\citep{ju2025momagraph}
      & 73.5 & 46.7 & \HeroNext{79.6} & \HeroBest{69.8}
      & \HeroBest{97.7} & \HeroNext{99.4} & 46.1 \\
    RoboBrain2.5-8B-NV~\citep{robobrain25}
      & \HeroNext{73.9} & \HeroNext{65.3} & 75.6 & \HeroBest{69.8}
      & 93.6 & 97.6 & \HeroNext{50.7} \\
    Qwen2.5-VL-7B-Instruct~\citep{bai2025qwen25vl}
      & 66.6 & 50.7 & 58.2 & \HeroNext{63.8}
      & 95.9 & \HeroBest{100.0} & 40.8 \\
    LLaVA-OneVision-7B~\citep{llava_onevision}
      & 70.4 & 49.3 & 56.0 & \HeroNext{63.8}
      & \HeroBest{97.7} & \HeroNext{99.4} & \HeroBest{58.8} \\
    Molmo2-ER~\citep{molmo2er}
      & 63.1 & 37.3 & 54.9 & 55.6
      & 92.2 & 94.0 & 45.1 \\
    \midrule
    \HeroModel{\mbox{E0-Select (8B)}}
      & \HeroBest{75.2} & \HeroBest{73.3}
      & \HeroBest{82.9} & \HeroNext{63.8}
      & \HeroNext{96.3} & 98.2 & \HeroNext{50.7} \\
    \bottomrule
  \end{tabular*}
  \arrayrulecolor{black}
\end{table}

\textcolor{black}{Under the Graph-then-Plan protocol,
\textbf{\mbox{E0-Select (8B)}} achieves the highest overall
accuracy among the evaluated models (75.2\%,
Table~\ref{tab:progress-main}).
It also ranks first on Sequence Planning (73.3\%) and
Object Selection (82.9\%), with the largest improvement
over the strongest competing model observed on Sequence
Planning (8.0 percentage points).
On Affordance Reasoning and Effect Prediction,
\textbf{\mbox{E0-Select (8B)}} achieves accuracies of
96.4\% and 98.2\%, respectively.}

\FloatBarrier

\subsection{Ablation Studies}
\label{sec:ablation-studies}
\label{sec:supp-evidence-boundaries}

We examine how the future-motion prediction target and the conditioning
strategy used during \mbox{System~1} pretraining affect task success on
RoboCasa-GR1. Both ablations use the same 300 hours of motion data.
Within each study, we use the same training windows for all variants
and pretrain each variant for 99{,}029 updates with a global batch
size of 512 windows. We then fine-tune all variants to predict native
robot actions on RoboCasa-GR1 using the same procedure.
\textcolor{black}{For each fine-tuned policy, we report the unweighted
mean success rate across all 24 RoboCasa-GR1 tasks.}

\subsubsection{Motion Representation}
\label{sec:supp-target-comparison}

We vary the representation of future motion while keeping the
conditioning strategy fixed. During pretraining, \mbox{System~1} predicts
source-specific motion coordinates, SMPL body pose, or the
64-dimensional motion latents of the shared whole-body motion
representation (Section~\ref{sec:canonical-skeleton}).
All three variants use a 256-dimensional output head. We standardize
each target coordinate and compute the pretraining loss only over
the output dimensions corresponding to the chosen target.

The 66-dimensional SMPL target encodes global orientation and the
rotations of 21 body joints in axis--angle form. We use aligned SMPL
poses when available. Otherwise, we fit
SMPL-H~\citep{romero2017embodiedhands} to trajectories on
the canonical humanoid skeleton and retain the corresponding pose
parameters. The target excludes global translation and hand pose.

With motion latents as the pretraining target, the fine-tuned policy
achieves a mean success rate of \textcolor{black}{59.5\%}
across all 24 tasks,
\textcolor{black}{compared with 53.7\% for SMPL body pose
and 53.8\% for source-specific motion coordinates.}

\textcolor{black}{Among the three motion representations,
motion latents yield the highest mean success rate in five
of the seven task groups}
(Figure~\ref{fig:motion-supervision}).
\textcolor{black}{The gains are particularly pronounced on
Cutting Board and Microwave, where the policy achieves
success rates of 65.6\% and 59.0\%, respectively.
In both groups, this represents a gain of 12.0 percentage
points over the better of the two alternative representations.}

\begingroup
\setlength{\intextsep}{6pt}
\begin{figure}[H]
  \centering
  \captionsetup{skip=4pt}
  \ifheronPDF
    \includegraphics{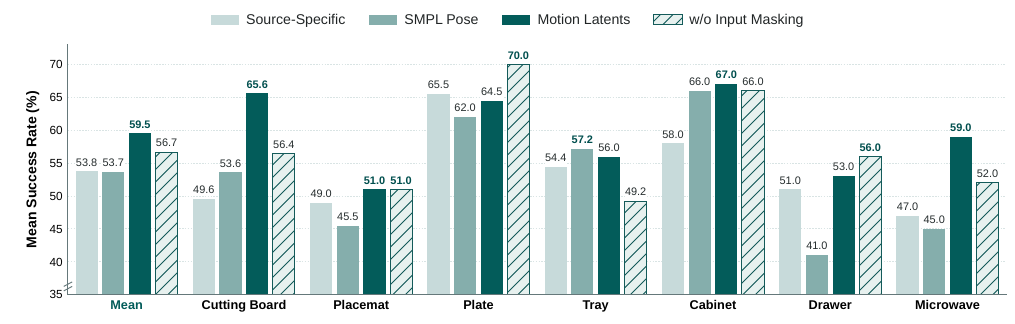}%
  \else
    \includegraphics[width=\linewidth]{fig/paper/GR1_zoom.pdf}%
  \fi
  \caption{\textbf{Mean success rates by task group on RoboCasa-GR1 (\%).}
  We group the 18 Pick-and-Place tasks by source surface (first four
  groups) and the six Place-and-Close tasks by target container
  (last three groups). Each bar shows the unweighted mean across
  tasks in its group. The first three bars in each group compare
  prediction targets. The last two compare conditioning strategies
  for the same motion-latent target. Solid dark green bars indicate
  both masking steps from Section~\ref{sec:masked-input}. Hatched
  bars (\emph{w/o input masking}) indicate that all available
      inputs are retained without masking.}
  \label{fig:motion-supervision}
  \label{fig:pretrain-cmp}
\end{figure}
\endgroup

\subsubsection{Policy Conditioning}
\label{sec:conditioning-results}

We use motion latents as the prediction target in both settings and
vary only how we mask the inputs to \mbox{System~1} during pretraining.
The baseline retains all available inputs for each training window.
In the second setting, we sample one of the four input configurations
described in Section~\ref{sec:masked-input} and retain only the
specified inputs available for that window. If the body state is
retained, we independently mask it with probability 0.20.

\textcolor{black}{With input masking, the mean success rate
across all 24 tasks increases from 56.7\% to 59.5\%,
a gain of 2.8 percentage points.}
\textcolor{black}{The largest gains occur on Cutting Board,
Microwave, and Tray, where input masking improves the mean
success rate by 9.2, 7.0, and 6.8 percentage points,
respectively} (Figure~\ref{fig:motion-supervision}).
This comparison measures the combined effect of configuration-based
input masking and independent body-state masking.

\FloatBarrier

\section{Related Work}
\label{sec:related_work}

\subsection{System Architectures}

\textcolor{black}{Early dual-system architectures for robot manipulation separate task reasoning from action generation.}
\textcolor{black}{In 2024, Zhu et al.\ introduced RFST~\citep{zhu2024rfst}. Its \mbox{System~1} executes straightforward instructions directly. When an instruction requires planning, \mbox{System~2} identifies subtasks for the robot policy to execute.}
\textcolor{black}{Han et al.\ introduced DP-VLA~\citep{han2024dpvla} later that year. Its \mbox{System~2} processes language and scene observations at a lower frequency, and \mbox{System~1} uses the resulting features for faster action prediction.}
\textcolor{black}{Figure's Helix~\citep{figure2025helix} applies this
division of labor to humanoid upper-body control. \mbox{System~2} encodes
the instruction and scene observations into a latent representation
for the \mbox{System~1} visuomotor policy.}
Even with fixed visual features, adapting the readout can improve
performance on downstream multimodal tasks~\citep{zhu2026featurefidelity}.
For robot action prediction, a decoder can combine features from
neighboring layers of a vision--language backbone with the robot's
proprioceptive state~\citep{zhang2026lira}.

\textcolor{black}{In some architectures, \mbox{System~1} specifies the desired motion and \mbox{System~0} provides low-level feedback control. The role of \mbox{System~0} depends on the task.}
\textcolor{black}{In Sharpa's CraftNet~\citep{sharpa2026craftnet}, \mbox{System~1} uses a subtask instruction from \mbox{System~2} to specify the approach motion and hand pose. \mbox{System~0} uses tactile feedback to adjust the hand and fingers during contact.}
\textcolor{black}{Dex-S0~\citep{houssaini2026dexs0} also addresses hand--object interaction. It refines a coarse trajectory into a multi-finger action sequence using a skill label, wrist-camera depth images, and proprioceptive feedback.}
\textcolor{black}{In Helix~02~\citep{figure2026helix02}, Figure added \mbox{System~0} to its original architecture for whole-body control. This controller tracks joint targets from \mbox{System~1} while maintaining balance and responding to contact.}

\textcolor{black}{Whole-body controllers differ in the commands they accept from the action policy~\citep{he2025hover,yang2026sphlm}.}
\textcolor{black}{In $\Psi_0$~\citep{wei2026psi0}, \mbox{System~0} maps torso orientation and base commands to joint targets for the waist and legs.}
\textcolor{black}{On the Unitree G1, GR00T~2~Turbo~\citep{nvidia2026groot2} predicts whole-body motion tokens as \mbox{System~1}. SONIC~\citep{luo2026sonic} decodes these tokens into joint position targets as \mbox{System~0}.}
WholeBodyVLA~\citep{jiang2025wholebodyvla} decodes latent actions into dual-arm joint commands and locomotion commands.
HANDOFF~\citep{yang2026handoff} accepts a target position for each wrist, a planar base velocity command, and a target root height.

\textcolor{black}{A wrist target specifies where to reach but leaves open how the rest of the body should move.}
Reaching a target may require a change in foot placement or posture as well as arm motion~\citep{kanoun2011footplacements,yeom2026oclo}.
Classical whole-body controllers coordinate these objectives through task priorities~\citep{escande2014hierarchical}.
Sentis and Khatib~\citep{sentis2006wholebody} enforce physical constraints, prioritize operational-space tasks, and use the remaining degrees of freedom to regulate posture.
Learned controllers can acquire whole-body coordination through motion tracking~\citep{liao2026beyondmimic}.
HumanPlus~\citep{fu2025humanplus} and OmniH2O~\citep{he2025omnih2o} use tracking for whole-body teleoperation, then train autonomous policies from the resulting demonstrations.
R2S2~\citep{zhang2025r2s2} trains a planner to sample from a latent space of motor primitives for whole-body reaching.

\textcolor{black}{Across embodiments, the same reaching motion can require different robot commands.}
GR00T~N1~\citep{bjorck2025grootn1} uses embodiment-specific encoders and decoders to accommodate different robot action spaces.
In \mbox{HERON-E0}, we distinguish the motion observed during task execution from the commands used to produce it on a particular robot.
\textcolor{black}{A human wrist trajectory, for example, can supervise \mbox{System~1} during pretraining even when no action labels are available for the target robot.}

\subsection{Motion Representations}

\textcolor{black}{Motion trajectories can serve as references for imitation or as training data for learning motion representations~\citep{peng2022ase,xu2023xskill}.}
\textcolor{black}{In physics-based character animation, DeepMimic~\citep{peng2018deepmimic} combines a reward for imitating a reference motion with a task reward.}
\textcolor{black}{AMP~\citep{peng2021amp} learns a reward function from motion clips to encourage a simulated character to reproduce the demonstrated movement style.}
SONIC~\citep{luo2026sonic} trains a whole-body tracking controller for humanoid robots on large-scale motion-capture data.
Its encoders map human, robot, and hybrid motion commands into a shared latent space for control.

\textcolor{black}{Task demonstrations often describe only part of the motion.}
\textcolor{black}{Manipulation data may specify an end-effector trajectory~\citep{liu2025trajbooster}, while navigation data may describe the motion of a mobile base~\citep{shah2023gnm}.}
\textcolor{black}{UMI~\citep{chi2024umi} derives end-effector trajectories from handheld gripper demonstrations.}
\textcolor{black}{ViNT~\citep{shah2023vint} represents navigation actions as relative waypoints.}
\textcolor{black}{Navigation policies can also predict discrete motion tokens that decode into a local 3D trajectory for closed-loop tracking~\citep{zhao2026nereidvla}.}
\textcolor{black}{EgoMimic~\citep{kareer2024egomimic} trains a single policy on egocentric human manipulation data and robot demonstrations.}

\textcolor{black}{Predicting future motion also provides a pretraining objective for robot policies.}
\textcolor{black}{Moto~\citep{chen2025moto} pretrains a model on video by predicting the next latent motion token.}
\textcolor{black}{WholeBodyWAM~\citep{zhang2026wholebodywam} maps human and humanoid trajectories to a canonical representation.}
\textcolor{black}{It pretrains a language-conditioned motion expert to predict future whole-body motion.}
CHAMP~\citep{han2026champ} pretrains a vision--language model to predict future body motion, hand motion, or both, depending on the annotations available in each dataset.

In \mbox{HERON-E0}, an observed wrist or mobile-base trajectory constrains motion completion on a canonical humanoid skeleton.
We retarget whole-body locomotion trajectories to the same skeleton.
\textcolor{black}{A fixed mapping converts} the completed and retargeted trajectories into a shared whole-body motion representation.
\textcolor{black}{Given the observations and task cues available in each source, \mbox{System~1} predicts the latent sequence for a future motion segment.}

\subsection{Spatial Goals for Manipulation}

\textcolor{black}{At execution time, a manipulation instruction can identify the target object while leaving the interaction site unspecified~\citep{fang2024moka,zhu2025lmaffordance3d}.}
\textcolor{black}{Prior work has used points, value maps, and keypoint constraints to guide motion in the observed scene.}
Where2Act~\citep{mo2021where2act} predicts which points on an articulated object are suitable for a given action, such as pushing or pulling.
\textcolor{black}{RoboPoint~\citep{yuan2024robopoint} predicts points in the image plane from a language instruction and an image.}
\textcolor{black}{VoxPoser~\citep{huang2023voxposer} composes 3D value maps for motion planning.}
ReKep~\citep{huang2024rekep} expresses manipulation tasks through constraints on the spatial relationships among 3D keypoints.

\textcolor{black}{Across camera views, a 3D bounding box in a shared scene coordinate frame can serve as a reference for identifying the same object~\citep{liu2026openspatial}.}
Point-based methods differ in the visual information they use to localize an interaction site in 3D~\citep{parashar2023slap,gupta2026precise}.
SpatialPoint~\citep{zhu2026spatialpoint} uses RGB-D observations to predict points on object surfaces or in free space.
ZeroDex~\citep{kim2026zerodex} fuses 2D predictions from calibrated RGB views to recover 3D contact points, placement targets, and tool-motion anchors.
\textcolor{black}{In \mbox{HERON-E0}, a subtask instruction can serve directly as the grounding query when it identifies the operation and the target object or part.}
\textcolor{black}{Given this query and one or more ordered RGB views, \textbf{\mbox{E0-Ground}} predicts a metric 3D interaction point and an interaction direction.}
\textcolor{black}{The first view defines the reference camera frame.}
\textcolor{black}{In \textbf{\mbox{AFFORA-4M}}, we use scene geometry to express each annotated point in this frame.}
\textcolor{black}{This also covers sites visible only in an auxiliary view.}
\textcolor{black}{For spatially guided execution, we map the predicted point to the goal representation used during fine-tuning.}
\mbox{System~1} receives this spatial goal alongside the subtask instruction.

\textcolor{black}{In a multi-step task, the relevant interaction site depends on which subtask the robot should execute next~\citep{huang2023innermonologue,liu2026palm}.}
\textcolor{black}{When several interactions involve the same objects, the observed motion can help identify which interaction has already taken place~\citep{zhu2026sceneshortcuts}.}
SayCan~\citep{ahn2022saycan} combines language-model scores with estimates of skill feasibility to select the next skill.
Hi Robot~\citep{shi2025hirobot} communicates the selected subtask to the action policy through language.
\textcolor{black}{MomaGraph~\citep{ju2025momagraph} represents object states and actionable parts in a task-oriented scene graph for planning.}
\textcolor{black}{KINO~\citep{chen2026kino} uses observations and execution feedback to select whole-body keyframes from a library and retarget them to the scene.}
\textcolor{black}{In \mbox{HERON-E0}, \textbf{\mbox{E0-Ground}} supplies the predicted point and interaction direction to \textbf{\mbox{E0-Select}}.}
\textcolor{black}{The selector uses these spatial cues, the task goal, current scene observation, and execution history to select a subtask whose prerequisites are met.}
\textcolor{black}{\mbox{System~1} receives the corresponding subtask instruction.}

\section{Conclusion and Future Work}

We present \textbf{\mbox{HERON-E0}}, a unified framework for
humanoid loco-manipulation that scales skill learning beyond
the demonstrations available on any single robot.
By predicting future motion in a shared whole-body motion
representation, \mbox{System~1} learns from heterogeneous human
and robot trajectories across embodiments.
A single checkpoint pretrained on approximately 10{,}000 hours
of motion data supports fine-tuning for manipulation, navigation,
and whole-body motion generation.

Within \mbox{System~2}, \textbf{\mbox{E0-Ground}} and
\textbf{\mbox{E0-Select}} connect 3D interaction grounding
with progress-conditioned subtask selection.
The resulting subtask instruction and spatial goal specify
the intended interaction and its location.
\mbox{System~1} coordinates locomotion and manipulation,
while \mbox{System~0} tracks the resulting body motion.

Under the \emph{Per-Suite} protocol, \textbf{\mbox{HERON-E0}}
achieves the highest mean success rate among the evaluated methods
on both \mbox{HUMANO} and \mbox{HUMANO-Plus}
(Table~\ref{tab:heron-humano}).
Across five real-world loco-manipulation tasks, motion pretraining
raises the mean success rate from 72.0\% to 90.0\%.
With only half the demonstrations per task, the pretrained policy
matches the mean success rate of the baseline trained on the full
set (Table~\ref{tab:real-vla}).

These findings show that learning from motion across embodiments
can reduce the need for demonstrations on the target robot.
Building on these results, we aim to compose learned skills
into longer sequences of interactions on physical humanoids.
We will investigate how robots can use execution feedback to
update spatial goals, revise subtask choices, and recover from
failed interactions in unfamiliar environments.

\par\vspace{12pt}
\section{Authors}
\label{sec:authors}

\noindent\begin{minipage}{\linewidth}
\setlength{\parskip}{0pt}
\raggedright
\linespread{1.15}\selectfont
\newcommand{\rolemark}[1]{%
  \textsuperscript{\textcolor{reportblue}{#1}}}

{\sffamily\bfseries Scalabot\par}
\vspace{6pt}

{\small
\rolemark{\(\ast\)}\,Equal contribution.\qquad
\rolemark{\Letter}\,Corresponding authors.\qquad
\rolemark{\textdagger}\,Project leader.\par
\rolemark{\textdaggerdbl}\,Contributors are listed
alphabetically by given name.\par}

\vspace{13.5pt}

{\sffamily\bfseries\color{reportblue}Core Contributors\par}
\vspace{6pt}

Puyue~Wang\rolemark{\(\ast\)},
Zhiliang~Zhu\rolemark{\(\ast\)},
Zijie~Yang, Zihao~Zhang, Yixuan~Liu,\\
Jiankun~Yang, Yinhan~Liu, Miao~Zhang,
Zheyuan~Jiang\rolemark{\Letter},
Baorui~Ma\rolemark{\Letter},
Chen~Yu\rolemark{\Letter}\rolemark{\textdagger}\par

\vspace{13.5pt}

\phantomsection
\label{sec:contributors}
{\sffamily\bfseries\color{reportblue}%
Contributors\rolemark{\textdaggerdbl}\par}
\vspace{6pt}

Bangyu~Qin, Jiahui~Yang, Ning~Cheng, Ruize~Chen,\\
Shengtao~Li, Shijie~Zhao, Xiaobo~Zhou, Yuxi~Wu\par

\end{minipage}\par

\clearpage
\begingroup
\raggedright\small
\phantomsection\addcontentsline{toc}{section}{References}
\bibliographystyle{plainnat}
\bibliography{references}
\endgroup

\end{document}